\documentclass[journal]{IEEEtran}

\usepackage{amsmath,amssymb,amsfonts}
\usepackage{algorithm}
\usepackage{algorithmic}
\usepackage{booktabs}
\usepackage{graphicx}
\usepackage{multirow}
\usepackage{cite}
\usepackage[hidelinks]{hyperref}
\hypersetup{
  pdftitle={Closed-Loop Physical Adversarial Attacks Against SAR Target Recognition via Incremental 3-D Coherent Scattering},
  pdfauthor={Shuo Wang, Dayong Tian, and Xiaoyang Li},
  pdfkeywords={automatic target recognition, corner reflector, physical adversarial attack, reinforcement learning, shooting and bouncing rays, synthetic aperture radar}
}

\graphicspath{{./figures/}}
\begin{document}

\title{Closed-Loop Physical Adversarial Attacks Against SAR Target Recognition via Incremental 3-D Coherent Scattering}

\author{Shuo~Wang, Dayong~Tian, and Xiaoyang~Li%
\thanks{Shuo Wang, Dayong Tian, and Xiaoyang Li are with the School of Electronics and Information, Northwestern Polytechnical University, Xi'an 710129, China (e-mail: wshuo@mail.nwpu.edu.cn; dayong.tian@nwpu.edu.cn; lixiaoyang@nwpu.edu.cn).}%
\thanks{\textit{(Corresponding author: Dayong Tian.)}}}

\markboth{IEEE Transactions on Aerospace and Electronic Systems}%
{Wang \MakeLowercase{\textit{et al.}}: Closed-Loop Physical Adversarial Attacks Against SAR Target Recognition}

\maketitle

\begin{abstract}
Passive physical attacks against synthetic aperture radar (SAR) automatic target recognition (ATR) deploy metallic corner reflectors to perturb target signatures without active emissions. Most existing methods, however, optimize two-dimensional (2-D) additive scattering proxies over thousands of queries, omitting three-dimensional (3-D) electromagnetic interactions among reflectors, the vehicle hull, and rough terrain. Evaluating identical trihedral layouts on measured-data-aligned 3-D vehicle scenes shows that neglecting 3-D scene interactions overestimates the conditional attack success rate (ASR) by $47.8$ percentage points ($71.1\%$ under exact free-space coherent superposition versus $23.3\%$ under full-scene 3-D ray tracing), as the vehicle hull occludes $42.2\%$ of reflector apices. To make closed-loop 3-D optimization practical, we develop a two-level incremental coherent shooting and bouncing rays with physical theory of diffraction (SBR-PTD) solver via four-term signed echo deposition, achieving an $11.5\times$ speedup over persistent GPU full-scene retracing within $2.43\%$ single-look complex relative $L_2$ error. Paired with a radar-aligned near-ground polar parameterization, our contextual bandit optimizer (Polar Set-SAC with critic upper-confidence-bound gradient ascent) attains $81.9\%$ ASR from scratch within 120 online 3-D evaluations (about $29\text{ s}$ with vectorized critics on dual GPUs), outperforming Cartesian trust-region Bayesian optimization ($66.7\%$) while withstanding $\pm 15\text{ mm}$ placement jitter and $16^\circ$ depression shift. Concentrated along radar-illuminated near-hull flanks, the learned layouts avoid cell-averaging constant false alarm rate (CA-CFAR) reference-ring contamination; incorporating cross-vehicle offline priors further stabilizes search variance and raises central target CA-CFAR retention above $83\%$.
\end{abstract}


\section{Introduction}
\label{sec:intro}

Synthetic aperture radar (SAR) provides all-weather, day-and-night microwave imaging of ground targets through coherent range-Doppler synthesis~\cite{moreira2013tutorial}. Deep neural networks trained on standard X-band benchmarks such as Moving and Stationary Target Acquisition and Recognition (MSTAR) and the Synthetic and Measured Paired Labeled Experiment (SAMPLE) achieve high classification accuracy across convolutional, residual, transformer, and complex-valued architectures~\cite{ross1998standard,lewis2019sample,chen2016target,he2016deep,dosovitskiy2021image,zhang2017complex}. Nevertheless, coherent SAR signatures are governed by sparse dominant scattering centers, leaving deep automatic target recognition (ATR) models vulnerable to localized adversarial perturbations~\cite{li2021adversarial,peng2022scattering}.

Research on adversarial attacks against SAR ATR has progressed from digital pixel manipulation to physically deployable radar deception. Early pixel-level perturbations adapted from optical vision~\cite{madry2018towards,li2021adversarial,fu2024transferable} and localized image-domain stickers~\cite{zhang2024sticker} edit image intensities directly without respecting slant-range layover or coherent phase history. Echo-domain phase modulation~\cite{xia2023sarpega,hou2026phase} restores signal-level physical consistency, but field deployment requires active transponders, pulse synchronization, or time-varying metasurfaces that introduce emission risk. As a result, passive radar deception via metallic trihedral corner reflectors has emerged as a practical physical threat. Recent passive scatterer methods optimize reflector placement using gradient relaxation on attributed scattering centers (SMGAA)~\cite{peng2022scattering}, differential evolution (QSMA)~\cite{qin2025qsma}, physical-optics (PO) scattering templates (SAR-PAA)~\cite{ma2025sarpaa}, multi-aspect black-box search (SAIPAS)~\cite{lemeire2025saipas}, and policy-gradient reinforcement learning (RL-ASGM)~\cite{zhou2026rlasgm}.

Despite avoiding active transmitters, existing passive scatterer attacks face two coupled bottlenecks in full 3-D electromagnetic (EM) scenes. On the physical side, scattering-guided optimizers rely either on the 2-D attributed scattering center model (ASCM)~\cite{potter1997attributed,peng2022scattering,qin2025qsma,zhou2026rlasgm} or on superimposing isolated PO/range-Doppler reflector responses onto clean target chips~\cite{ma2025sarpaa,lemeire2025saipas}. Although PO-based templates improve aspect-dependent reflector modeling, linear superposition still assumes unobstructed radar line of sight (LOS) around the target. It omits vehicle-hull occlusion on leeward reflectors, ground-shadow truncation over rough terrain, and multi-bounce coupling between reflectors and armor facets. On the algorithmic side, evolutionary and on-policy reinforcement learning (RL) scatterer optimizers typically require $10^3$--$5\times 10^3$ evaluations per target on fast 2-D proxies~\cite{qin2025qsma,zhou2026rlasgm}. Inside a three-bounce shooting and bouncing rays (SBR) solver with physical theory of diffraction (PTD), hereafter SBR-PTD~\cite{ling1989shooting,ufimtsev2007fundamentals}, each full-scene vehicle-plus-clutter render takes $2.4$--$4.4\text{ s}$ on modern ray-tracing graphics processing units (GPUs). Thousand-query optimization then requires hours per target, while nonconvex hull exclusion zones and reflector permutation symmetry stall standard Cartesian search under tight query budgets.

This article addresses both bottlenecks in a closed-loop 3-D coherent scattering framework. Our main contributions are threefold:
\begin{enumerate}
    \item \emph{3-D Scene-Interaction Gap and Incremental Solver:} Evaluating identical reflector layouts under analytical 2-D superposition, exact free-space SBR-PTD superposition, and full-scene 3-D ray tracing shows that omitting vehicle occlusion and multipath inflates apparent ASR by $47.8$ percentage points ($71.1\%$ versus $23.3\%$, with $42.2\%$ of reflector apices occluded). We develop a two-level OptiX instance acceleration structure (IAS) with four-term signed coherent echo deposition over a locked receive window, achieving an $11.5\times$ speedup over persistent GPU retracing within $2.43\%$ single-look complex (SLC) relative $L_2$ error.
    \item \emph{Tight-Budget Polar Set-SAC Optimization:} We pair a radar-aligned near-ground polar parameterization with a contextual bandit optimizer ($\gamma = 0$) combining circular Fourier set-attention critics, soft actor-critic (SAC) proposals, and differentiable critic upper-confidence-bound ascent (UCB-GD). Under an equal 120-call online budget ($\approx 29\text{ s}$ with vectorized critics on dual GPUs), the zero-prior variant attains $81.9\%$ nominal ASR across three leave-one-vehicle-out (LOVO) folds, outperforming Cartesian trust-region Bayesian optimization (TuRBO, $66.7\%$) and differential evolution (DE, $64.8\%$).
    \item \emph{3-D Deployment Physics and Cross-Vehicle Prior Trade-Off:} Spatial analysis shows why closed-loop 3-D search avoids cell-averaging constant false alarm rate (CA-CFAR) self-masking: unlike 2-D additive optimization (which places $38.3\%$ of reflectors in the leeward hull shadow and drops central retention to $61.0\%$), our policy concentrates $83.3\%$--$86.7\%$ of reflectors along illuminated near-hull flanks ($\bar{\delta} = 0.49$--$0.71\text{ m}$). Two-level three-vehicle ablations decouple polar geometry from search and show that cross-vehicle offline prior regularization trades white-box surrogate ASR under heavy-hull shift for higher central CA-CFAR retention ($83.8\%$--$91.4\%$) and halved placement-jitter dispersion.
\end{enumerate}

Section~\ref{sec:related} reviews related work, Section~\ref{sec:method} details the incremental SBR-PTD solver and Polar Set-SAC optimizer, Section~\ref{sec:experiments} presents benchmarks and ablations, Section~\ref{sec:discussion} discusses scope boundaries, and Section~\ref{sec:conclusion} concludes the article.

\section{Related Work}
\label{sec:related}

\subsection{Digital, Active, and Passive Physical Attacks on SAR ATR}
Early SAR ATR vulnerability studies transferred digital $\ell_p$-norm attacks~\cite{madry2018towards,xie2019improving} to magnitude SAR images~\cite{li2021adversarial} or joint spatial-frequency domains~\cite{fu2024transferable}. Because arbitrary pixel edits violate coherent range-Doppler imaging~\cite{moreira2013tutorial}, subsequent work restricted perturbations to localized patches~\cite{zhang2024sticker} or modulated echo-domain phase sequences via active transponders and time-varying metasurfaces~\cite{xia2023sarpega,hou2026phase}. While echo modulation respects signal formation, active jammers and synchronized metasurfaces entail substantial hardware complexity and electromagnetic emission risk.

Passive scatterer attacks avoid active hardware by placing canonical reflectors around the target. Grounded in the 2-D ASCM~\cite{potter1997attributed}, SMGAA~\cite{peng2022scattering} optimizes attributed scatterer parameters via gradient relaxation, QSMA~\cite{qin2025qsma} guides black-box DE with confused-class priors, and RL-ASGM~\cite{zhou2026rlasgm} applies autoregressive REINFORCE~\cite{williams1992simple} to superimpose ASCM scatterer magnitudes onto detection chips. Moving toward 3-D physical realism, SAR-PAA~\cite{ma2025sarpaa} models corner-reflector placement through PO point responses, SAR-PATT~\cite{luo2024sarpatt} maps perturbations onto 3-D mesh facets, and SAIPAS~\cite{lemeire2025saipas} combines PO aspect-angle patterns with range-Doppler imaging to benchmark DE, genetic algorithms, and Bayesian optimization (BO) across target orientations. While SAIPAS advances multi-aspect passive reflector optimization, superimposing isolated scatterer responses onto 2-D target chips still omits 3-D vehicle-hull occlusion, shadow truncation, and hull-reflector multipath. Furthermore, existing black-box scatterer optimizers typically require thousands of queries~\cite{qin2025qsma,zhou2026rlasgm}, which becomes prohibitive inside full-scene 3-D ray tracing.

\subsection{GPU-Accelerated High-Frequency SAR Simulation}
At X-band ($9.6\text{ GHz}$, $\lambda \approx 3.12\text{ cm}$), armored vehicles span over $200\lambda$, making full-wave solvers impractical inside an iterative optimization loop. High-frequency SBR combining geometrical optics (GO), PO, and PTD edge diffraction~\cite{ling1989shooting,ufimtsev2007fundamentals} serves as the standard asymptotic solver for spotlight SAR synthesis alongside ray-tracing frameworks~\cite{auer2010ray} and backprojection imaging~\cite{ulander2003synthetic}. Hardware ray-tracing engines, such as NVIDIA OptiX~\cite{parker2010optix}, accelerate static ray-triangle intersection by more than an order of magnitude, and two-level acceleration hierarchies support submillisecond rigid-body updates. Even so, re-tracing an entire $K$-distributed rough ground plane~\cite{jakeman1976model} and multi-part vehicle mesh after each reflector move expends over $90\%$ of rays on unchanged background geometry. Our four-term signed deposition exploits spatial locality to reuse cached static echoes while preserving shadow truncation and local multi-bounce coupling.

\subsection{Sample-Efficient Black-Box and Reinforcement Learning Optimization}
Continuous physical layout search under nondifferentiable simulators typically employs DE~\cite{storn1997differential} or Gaussian process (GP) trust-region BO (TuRBO)~\cite{eriksson2019scalable}. Policy-gradient RL approaches in black-box adversarial attacks, such as RL-ASGM~\cite{zhou2026rlasgm}, learn parametric sampling distributions via on-policy REINFORCE~\cite{williams1992simple} without replay reuse, consuming $10^3$--$5\times 10^3$ queries per instance. Conversely, off-policy maximum-entropy RL supports aggressive sample reuse by combining soft actor-critic (SAC)~\cite{haarnoja2018soft}, bootstrapped epistemic ensembles~\cite{osband2016deep}, optimistic exploration (OAC)~\cite{ciosek2019better}, high update-to-data (UTD) dropout ensemble training~\cite{hiraoka2022dropout}, and reinforcement learning with prior data (RLPD)~\cite{ball2023efficient}. Formulating 3-D reflector placement as a single-step contextual bandit ($\gamma = 0$) with permutation-invariant set-attention critics~\cite{lee2019set} removes target-network bootstrapping bias and reduces query complexity by an order of magnitude to 120 3-D EM evaluations.

\section{Methodology}
\label{sec:method}

\begin{figure*}[!t]
  \centering
  \includegraphics[width=0.88\textwidth]{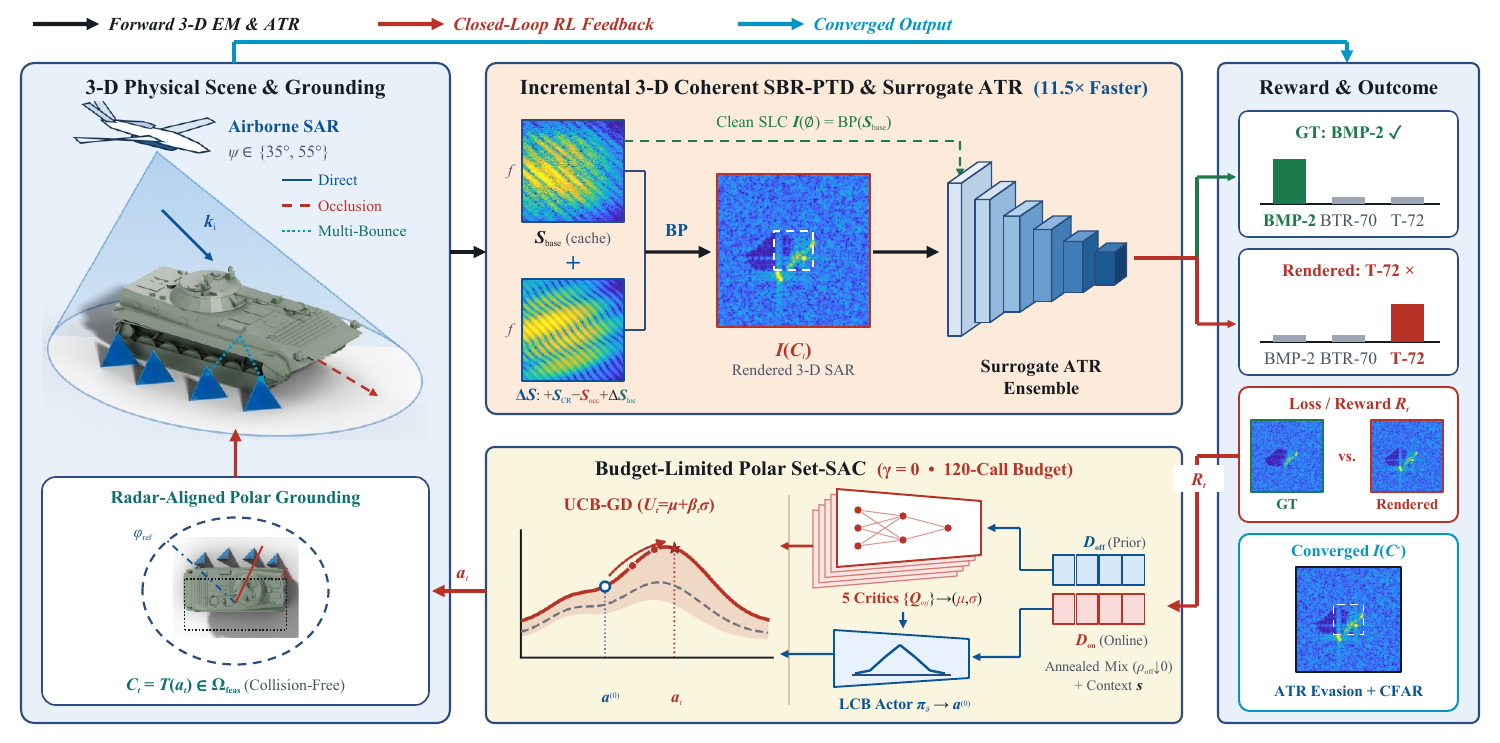}
  \caption{Overview of the proposed closed-loop 3-D physical SAR adversarial attack framework. Airborne SAR illumination ($\mathbf{k}_i$, $\psi \in \{35^\circ, 55^\circ\}$) interacts with the 3-D vehicle and $K=4$ grounded trihedral reflectors via direct return, occlusion, and multi-bounce coupling. A two-level OptiX IAS executes four-term incremental SBR-PTD in the complex echo domain ($\boldsymbol{S}_{\mathrm{base}} + \Delta\boldsymbol{S}$, $11.5\times$ faster; Fig.~\ref{fig:physics_four_term}) and coherent backprojection (BP) to form the rendered image $I(\mathcal{C}_t)$. Comparing ground-truth (GT) and rendered ATR outputs yields a normalized minimax-margin reward $R_t$ into a 120-call Polar Set-SAC loop ($\gamma = 0$) with optional annealed mixed replay ($\rho_{\mathrm{off}} \downarrow 0$), five set-attention critics, LCB actor, UCB-GD ascent, and polar grounding $\mathcal{C}_t = \mathcal{T}(\mathbf{a}_t) \in \Omega_{\mathrm{feas}}$.}
  \label{fig:framework}
\end{figure*}

Fig.~\ref{fig:framework} illustrates the proposed closed-loop 3-D physical adversarial attack framework. We formalize the threat model and constrained optimization problem (Section~\ref{subsec:problem}), define the watertight reflector geometry and noncollision constraints (Section~\ref{subsec:geom}), derive the two-level incremental coherent SBR-PTD solver (Section~\ref{subsec:incremental}), and detail the radar-aligned polar parameterization and Polar Set-SAC optimizer (Section~\ref{subsec:rlpd}).

\subsection{Problem Formulation and Threat Model}
\label{subsec:problem}

We consider an attacker with known 3-D target geometry $\mathcal{M}_{\mathrm{veh}}$ resting on a rough ground plane $\mathcal{M}_{\mathrm{gnd}}$ and white-box access to a surrogate ATR ensemble $\mathcal{E}_{\mathrm{surr}}$ that classifies the clean vehicle into true class $y$. In the right-handed world frame $(x\text{ East},\, y\text{ North},\, z\text{ Up})$, a right-looking spotlight SAR platform flies along compass heading $\psi$ (measured clockwise from $+y$) with horizontal velocity $(\sin\psi, \cos\psi, 0)$ at depression angle $\theta_{\mathrm{dep}}$. Right-looking illumination points along the 3-D slant-range unit look vector $\hat{\mathbf{l}}(\psi) = (\cos\theta_{\mathrm{dep}}\cos\psi,\, -\cos\theta_{\mathrm{dep}}\sin\psi,\, -\sin\theta_{\mathrm{dep}})$, corresponding to the incident plane-wave wavevector $\mathbf{k}_i = k_0\hat{\mathbf{l}}(\psi)$ with free-space wavenumber $k_0 = 2\pi/\lambda$. Its horizontal projection $\hat{\mathbf{l}}_{\mathrm{xy}}(\psi) = (\cos\psi, -\sin\psi, 0)$ places the radar sensor along $-\hat{\mathbf{l}}_{\mathrm{xy}}$ at horizontal polar azimuth $\phi(\psi) = 180^\circ - \psi$ from the target. Over an expected heading sector $\mathcal{V}_{\mathrm{opt}} = \{35^\circ, 55^\circ\}$ centered at $\psi_{\mathrm{ref}} = 45^\circ$ and nominal $\theta_{\mathrm{dep}} = 17^\circ$, the sector-midpoint radar azimuth lies in Quadrant~II at $\phi_{\mathrm{ref}} = 135^\circ$.

To perturb the signature passively, the attacker deploys $K = 4$ identical metallic trihedral corner reflectors with 3-D poses $\mathcal{C} = \{\mathbf{c}_k\}_{k=1}^K$, where $\mathbf{c}_k = (x_k, y_k, z_k, \boldsymbol{\omega}_k)$ denotes world coordinates and intrinsic ZYX Euler angles. A flat-bottomed trihedral resting on horizontal ground has a natural symmetry-axis elevation of $\arcsin(1/\sqrt{3}) \approx 35.3^\circ$. Modeling a terrain-constrained reconnaissance corridor or prioritized threat sector, we tilt each cavity axis via an approximately $15.3^\circ$ field base wedge to a fixed sector-midpoint boresight $(\phi_k^{\mathrm{aim}}, \theta_k^{\mathrm{aim}}) = (135^\circ, 20^\circ)$. This aligns the retroreflective main lobe with $16^\circ$--$17^\circ$ grazing incidence without expending tight query budgets on narrow-beam aiming misalignment, while wider-sector coverage can be achieved through a staggered multi-azimuth deployment. For each heading $\psi \in \mathcal{V}_{\mathrm{opt}}$, the coherent 3-D EM imaging operator $\mathcal{F}_\psi(\mathcal{C})$ synthesizes the complex SLC chip $I_\psi(\mathcal{C}) \in \mathbb{C}^{128 \times 128}$.

Enforcing vehicle noninterpenetration, pairwise reflector separation, exact ground contact, and guard-band separation from the outer clutter normalization ring yields the constrained optimization problem
\begin{equation}
\begin{aligned}
\min_{\mathbf{a} \in [-1, 1]^{2K}} \quad & \mathcal{L}\big(\mathcal{T}(\mathbf{a});\, \mathcal{V}_{\mathrm{opt}}, \mathcal{E}_{\mathrm{surr}}\big) \\
\text{subject to} \quad & \mathcal{C} = \mathcal{T}(\mathbf{a}) \in \Omega_{\mathrm{feas}},
\end{aligned}
\label{eq:problem}
\end{equation}
where $\mathcal{T}: [-1,1]^{2K} \to \Omega_{\mathrm{feas}}$ maps continuous polar actions deterministically into the feasible physical layout domain $\Omega_{\mathrm{feas}}$, and $\mathcal{L}$ denotes an input-diversified minimax classification margin loss on $\{I_\psi(\mathcal{C})\}_{\psi \in \mathcal{V}_{\mathrm{opt}}}$. Optimized layouts $\mathcal{C}^*$ are subsequently evaluated out-of-sample across unseen viewing geometries, black-box ATR architectures, and two-stage CFAR-to-ATR pre-screening (Section~\ref{sec:experiments}), where preserving central target detection avoids triggering anomalous track-loss alerts while inducing downstream misclassification.

\subsection{Physically Realizable Reflector Geometry and Constraints}
\label{subsec:geom}

Each scene places a $1{:}1$ multi-part vehicle mesh $\mathcal{M}_{\mathrm{veh}}$ on a $60\text{ m} \times 60\text{ m}$ $K$-distributed rough ground plane ($z = 0$) with $K = 4$ perfect electric conductor (PEC) trihedral corner reflectors (CRs). Because asymptotic ray tracing culls back-facing triangles, zero-thickness open sheets allow unphysical rear-aspect ray transmission. Therefore, each reflector is modeled as a watertight 12-facet solid-walled trihedral ($\Delta A \le 5 \times 10^{-4}\text{ m}^2$) with inner leg length $L_{\mathrm{leg}} = 0.40\text{ m}$, wall thickness $d_{\mathrm{w}} = 4.0\text{ mm}$, and zero surface roughness ($h_{\mathrm{rms}} = 0$). At $9.6\text{ GHz}$, its analytical monostatic peak radar cross section (RCS) is $\sigma_{\max} = 4\pi L_{\mathrm{leg}}^4 / (3\lambda^2) = 109.96\text{ m}^2$ ($+20.41\text{ dBsm}$), though all scenes compute scattered fields directly via SBR-PTD without analytical amplitude rescaling.

For reflector $k$ with boresight $(\phi_k^{\mathrm{aim}}, \theta_k^{\mathrm{aim}})$, Euler angles $\boldsymbol{\omega}_k$ align the cavity symmetry axis $(1,1,1)/\sqrt{3}$ with the boresight vector, and the vertical coordinate is locked to the rotated mesh vertices $\mathcal{U}_k$ to prevent floating or ground penetration:
\begin{equation}
z_k = -\min_{\mathbf{u} \in \mathcal{U}_k} \big(\mathbf{R}(\boldsymbol{\omega}_k)\,\mathbf{u}\big)_z.
\label{eq:grounding}
\end{equation}
To prevent hull collision while permitting ground placement beneath elevated overhangs such as gun barrels above $1.2\text{ m}$, vehicle triangles are clipped against the near-ground slab $z \le 1.2\text{ m}$ while retaining exact edge-plane intersections. Expanding the resulting horizontal axis-aligned bounding box (AABB) $[x_{\min}, x_{\max}] \times [y_{\min}, y_{\max}]$ by clearance $d_{\mathrm{clr}} = 0.45\text{ m}$ defines the vehicle exclusion zone. A layout $\mathcal{C}$ satisfies $\mathcal{C} \in \Omega_{\mathrm{feas}}$ when all reflectors lie outside this expanded AABB, maintain pairwise spacing $\|(x_k, y_k) - (x_j, y_j)\|_2 \ge d_{\mathrm{sep}} = 0.55\text{ m}$ ($k \ne j$), satisfy~\eqref{eq:grounding}, and remain within radial disk $\sqrt{x_k^2 + y_k^2} \le r_{\max} = 5.40\text{ m}$. This outer radius leaves at least a $1.06\text{ m}$ ($5.2$ pixels) guard band inside the $6.46\text{ m}$ clutter normalization ring across all azimuths.

\subsection{Two-Level Incremental Coherent 3-D SBR-PTD Solver}
\label{subsec:incremental}

In horizontally transmitted and horizontally received (HH) X-band spotlight SAR (see Table~\ref{tab:sim_params}), the phase history $S(f_m, \phi_n)$ across $N$ slow-time pulses accumulates scattered fields up to bounce order $B = 3$. Under far-field plane-wave incidence, our GPU SBR-PTD solver traces 1--3 bounce GO/PO rays with Fresnel reflection on dielectric rubber tracks/tires ($\varepsilon_r = 3.0 - j0.1$) and PEC armor parts, integrates planar subtriangle PO currents analytically via Gordon's contour integral~\cite{gordon1975far}, evaluates first-order monostatic Ufimtsev PTD fringe currents~\cite{ufimtsev2007fundamentals} on directly LOS-illuminated sharp wedges, and adds Lambertian diffuse microroughness on vehicle surfaces ($\sigma^0 = 0.01$, $h_{\mathrm{rms}} = 0.5\text{ mm}$; zero roughness on PEC reflectors). Rough terrain is modeled via a dual-mechanism split in both reference and incremental solvers: single-bounce monostatic clutter follows an Oh bare-soil model~\cite{oh1992empirical} with $K$-distributed speckle~\cite{jakeman1976model} ($\nu = 1.6$) and calibrated thermal noise while suppressing duplicate 1-bounce PO on ground triangles, whereas 2--3 bounce ground-target coupling is traced via continuation-only specular ground facets attenuated by Kirchhoff soil roughness. Truncating ray tracing at $B = 3$ captures internal trihedral retroreflection and vehicle-ground-reflector coupling; omitted fourth-order ground-to-cavity paths require specular ground reflection into the $20^\circ$ upward-tilted aperture, where rough soil attenuates coherent specular power by $\exp(-g) \approx 0.51$ ($g = (4\pi h_{\mathrm{rms}}\sin\theta_{\mathrm{dep}}/\lambda)^2 \approx 0.68$) over a narrow grazing solid angle.

\begin{figure*}[!t]
  \centering
  \includegraphics[width=0.88\textwidth]{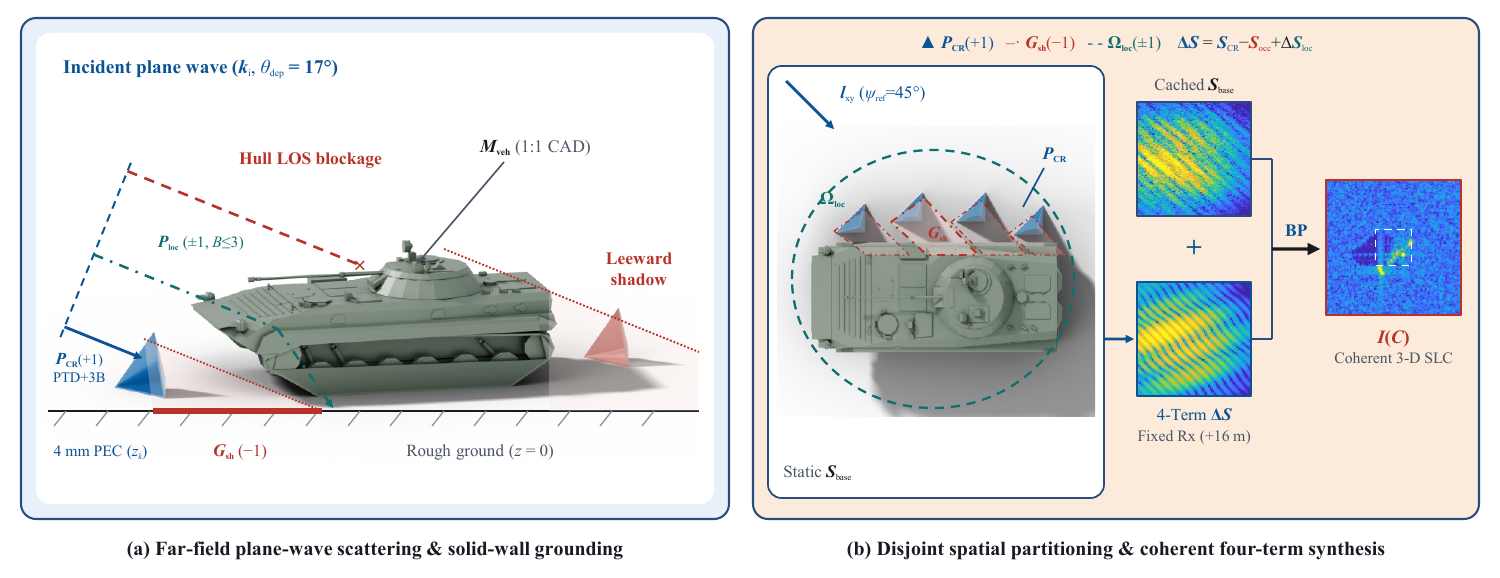}
  \caption{Far-field electromagnetic scattering mechanics and four-term incremental synthesis. (a) Under parallel plane-wave incidence ($\mathbf{k}_i$, $\theta_{\mathrm{dep}} = 17^\circ$), watertight $4\text{ mm}$ PEC trihedrals grounded at $z_k$ prevent rear-face leakage while capturing 1--3 bounce cavity returns and LOS PTD diffraction ($\mathcal{P}_{\mathrm{CR}}$, solid blue), local vehicle-ground-reflector coupling ($\mathcal{P}_{\mathrm{loc}}$, $B \le 3$, dash-dot teal), ground-shadow subtraction ($\mathcal{G}_{\mathrm{sh}}$, solid red), and hull LOS blockage into the leeward shadow (dashed/dotted red). (b) Top-down disjoint spatial partitioning along $\hat{\mathbf{l}}_{\mathrm{xy}}$ ($\psi_{\mathrm{ref}} = 45^\circ$) separates $\mathcal{P}_{\mathrm{CR}}$, down-range shadow $\mathcal{G}_{\mathrm{sh}}$, and local coupling zone $\Omega_{\mathrm{loc}}$ over cached static echo $S_{\mathrm{base}}$, coherently adding four-term complex echo deposition $\Delta S = S_{\mathrm{CR}} - S_{\mathrm{occ}} + \Delta S_{\mathrm{loc}}$ over a fixed $+16\text{ m}$ receive window and backprojecting (BP) to form the coherent 3-D SLC image $I(\mathcal{C})$.}
  \label{fig:physics_four_term}
\end{figure*}

Around any candidate layout $\mathcal{C}$, we define a local static interaction zone $\Omega_{\mathrm{loc}}(\mathcal{C})$ containing all static vehicle facets, continuation-only rough-ground facets, diffuse emitters, and static PTD wedges within a $r_{\mathrm{loc}} = 3.0\text{ m}$ sphere or a slant-range shadow cylinder aligned with $\hat{\mathbf{l}}$. Direct-clutter ground cells $\mathcal{G}_{\mathrm{sh}}(\mathcal{C})$ are collected inside the horizontal shadow strip behind each reflector ($[-0.8,\, z_{\max,\mathrm{CR}}/\tan\theta_{\mathrm{dep}} + 1.5]\text{ m}$ along $\hat{\mathbf{l}}_{\mathrm{xy}}$, $\pm 1.2\text{ m}$ cross-look). Retaining static vehicle and ground geometry acceleration structures (GAS) on the GPU within a two-level OptiX IAS updates rigid reflector transforms in $<0.3\text{ ms}$ and caches the clean SLC $I_{\mathrm{base}}$ once per aspect. As shown in Fig.~\ref{fig:physics_four_term}, the perturbed phase history is synthesized via four-term signed coherent deposition, partitioned strictly by the first-bounce origin facet:
\begin{equation}
\begin{aligned}
S(\mathcal{C}) &= S_{\mathrm{base}}
  + \underbrace{S(\mathcal{P}_{\mathrm{CR}};\,\mathcal{C})}_{\text{Term 1: CR paths}}
  - \underbrace{S_{\mathrm{occ}}\big(\mathcal{G}_{\mathrm{sh}}(\mathcal{C});\,\mathcal{C}\big)}_{\text{Term 2: ground shadow diff.}} \\
&\quad + \underbrace{S\big(\mathcal{P}_{\mathrm{loc}};\,\mathcal{C}\big) - S\big(\mathcal{P}_{\mathrm{loc}};\,\emptyset\big)}_{\text{Terms 3--4: local static coupling diff.}},
\end{aligned}
\label{eq:four_term}
\end{equation}
where $\mathcal{P}_{\mathrm{CR}}$ contains 1--3 bounce GO/PO paths and first-order LOS PTD wedge diffraction whose first bounce originates on $\mathcal{C}$ (capturing cavity triple-bounce, reflector-to-vehicle, reflector-to-ground, and inter-reflector coupling), $S_{\mathrm{occ}}$ subtracts 1-bounce clutter from clean-illuminated ground cells in $\mathcal{G}_{\mathrm{sh}}(\mathcal{C})$ occluded by $\mathcal{C}$, and $\mathcal{P}_{\mathrm{loc}}$ traces 1--3 bounce GO/PO paths and first-order PTD visibility changes whose first bounce originates in $\Omega_{\mathrm{loc}}(\mathcal{C})$ with and without $\mathcal{C}$. Because specular ground-bounce points into a grounded $0.40\text{ m}$ reflector ($z_{\max,\mathrm{CR}} \approx 0.45\text{ m}$) lie within $\le z_{\max,\mathrm{CR}}/\tan 17^\circ \approx 1.47\text{ m} < r_{\mathrm{loc}}$, $\mathcal{P}_{\mathrm{loc}}$ preserves reciprocal ground-to-reflector and ground-to-cavity 2--3 bounce paths alongside bidirectional hull LOS blockage along $\hat{\mathbf{l}}$, while disjoint first-bounce source sets ($\mathcal{P}_{\mathrm{CR}}$, $\mathcal{P}_{\mathrm{loc}}$, $\mathcal{G}_{\mathrm{sh}}$) prevent double-counting. Only secondary bounces from distant static facets outside $\Omega_{\mathrm{loc}}(\mathcal{C})$ onto $\mathcal{C}$ are omitted, yielding the $\approx 2.4\%$ mean complex $L_2$ residual verified in Section~\ref{subsec:full_em}.

To prevent range-bin phase drift across candidate moves, the receive window $(t_0, N_{\mathrm{fine}})$ is fixed at session initialization with a $+16.0\text{ m}$ margin over the static scene envelope on the fixed $128 \times 128$ imaging grid ($0.202\text{ m}$ pixel spacing). Range-compressed delta echoes (cuFFT) are backprojected on the GPU with 2-D Taylor weighting ($\bar{n} = 4$, $-35\text{ dB}$ sidelobes) and added coherently onto $I_{\mathrm{base}}$.

\subsection{Radar-Aligned Polar Parameterization and Polar Set-SAC}
\label{subsec:rlpd}

\subsubsection{Radar-Aligned Near-Ground Polar Parameterization}
World-frame $(x_k, y_k)$ coordinates waste queries inside the vehicle AABB and ignore angular periodicity around the hull. Fixing the polar reference angle to the sector midpoint $\phi_{\mathrm{ref}} = 135^\circ$ ($\psi_{\mathrm{ref}} = 45^\circ$) makes $\mathcal{T}(\mathbf{a})$ view-independent across $\mathcal{V}_{\mathrm{opt}}$ while mapping continuous actions $(a_{k,0}, a_{k,1}) \in [-1, 1]^2$ to near-ground polar coordinates $(\varphi_k, \delta_k)$ around the expanded AABB center $(c_x, c_y)$ with half-extents $(h_x, h_y)$:
\begin{equation}
\begin{aligned}
\varphi_k &= \phi_{\mathrm{ref}} + \pi a_{k,0}, \qquad
\delta_k = (2.8\text{ m})\left(\frac{a_{k,1} + 1}{2}\right)^{1.5}, \\
(x_k, y_k) &= (c_x, c_y) + \big(t_{\mathrm{box}}(\varphi_k) + \delta_k\big)\,(\cos\varphi_k, \sin\varphi_k),
\end{aligned}
\label{eq:polar}
\end{equation}
where $\Delta\varphi_k = \mathrm{wrap}(\varphi_k - \phi_{\mathrm{ref}}) = 0$ aligns $a_{k,0} = 0$ with the radar-illuminated flank across vehicles, $t_{\mathrm{box}}(\varphi_k) = \min(h_x/|\cos\varphi_k|,\, h_y/|\sin\varphi_k|)$ is the ray exit distance to the expanded AABB boundary, and the radial exponent $1.5$ concentrates resolution near the hull. During single-aspect offline collection at heading $\psi$, setting $\phi_{\mathrm{ref}} = 180^\circ - \psi$ preserves this sunlit alignment. The feasibility operator $\mathcal{T}(\mathbf{a})$ iteratively resolves pairwise spacing overlaps ($d < d_{\mathrm{sep}}$) and hull or radial boundary violations via symmetric axial repulsion and perimeter projection, applies~\eqref{eq:grounding}, and re-encodes $\mathbf{a}_{\mathrm{eff}} = \mathcal{T}^{-1}(\mathcal{C})$. All compared baselines share this identical repair operator.

\subsubsection{Minimax Margin Loss and Normalized Reward}
At each evaluation over boundary anchor views $\mathcal{V}_{\mathrm{opt}} = \{35^\circ, 55^\circ\}$, reflect-padded input diversity (DI)~\cite{xie2019improving} applies two random $\pm 4$-pixel ($\approx \pm 0.8\text{ m}$) shifts per view using a deterministic per-step generator shared across all optimizers ($|\mathcal{V}_{\mathrm{aug}}| = 6$). For surrogate $f \in \mathcal{E}_{\mathrm{surr}}$ (AConvNet, ResNet-18) and $v \in \mathcal{V}_{\mathrm{aug}}$, lower-capped margins $\tilde{m}_{f,v} = \max\big(z_{f,y}(I_v) - \max_{c \ne y} z_{f,c}(I_v),\, -0.8\big)$ are aggregated via $\ell_f = \overline{\tilde{m}}_f + 0.35\max_{v}\tilde{m}_{f,v}$ into the minimax loss
\begin{equation}
\mathcal{L}(\mathcal{C}) = 0.45\,\overline{\ell} + 0.55\,\max_{f \in \mathcal{E}_{\mathrm{surr}}} \ell_f,
\label{eq:loss}
\end{equation}
which reaches $-1.08$ at full margin saturation. Normalizing relative to the clean loss $\mathcal{L}_{\mathrm{clean}}$ removes baseline margin scale shifts across vehicles:
\begin{equation}
R(\mathbf{s}, \mathbf{a}) = \frac{\mathcal{L}_{\mathrm{clean}} - \mathcal{L}\big(\mathcal{T}(\mathbf{a})\big)}{\max(\mathcal{L}_{\mathrm{clean}} + 1.08,\, 1.0)}.
\label{eq:reward}
\end{equation}

\subsubsection{Contextual Bandit Set-SAC \texorpdfstring{($\gamma = 0$)}{(gamma = 0)} and UCB-GD}
Operating within a 120-query 3-D EM budget requires overcoming three coupled search bottlenecks in the 8-D polar space: temporal bootstrapping bias across incomplete intermediate layouts, $K! = 24$ reflector permutation symmetry, and sparse basin coverage over nonconvex hull-interaction landscapes. Our optimizer (termed \emph{Polar Set-SAC} from scratch and extended with offline prior replay~\cite{ball2023efficient} when auxiliary-vehicle transitions are available) addresses each bottleneck along a three-stage causal pipeline: 1) single-step contextual bandit regression ($\gamma = 0$) eliminates multi-step bootstrapping and wasted intermediate renders~\cite{zhou2026rlasgm}; 2) permutation-invariant circular Fourier set-attention critics collapse symmetric reflector orderings into a shared epistemic surrogate; and 3) a maximum-entropy actor seeds multimodal proposals for differentiable critic upper-confidence-bound ascent (UCB-GD) before invoking 3-D ray tracing.

Specifically, to condition cross-vehicle offline pretraining (reducing to a constant target bias during zero-prior online search), we extract a compact 20-D target context $\mathbf{s} \in \mathbb{R}^{20}$ once per scene from a cached clean reference SLC (at an off-grid interior reference heading $\psi = 48.5^\circ$ online; instantaneous $\psi$ offline) by pooling positive surrogate input-gradient saliency over the feasible ROI onto a $4 \times 4$ grid alongside four scalar clean-margin and occupancy statistics. With $\gamma = 0$, an ensemble of $E = 5$ critics $\{Q_{\omega_j}(\mathbf{s}, \mathbf{a})\}_{j=1}^{E}$ directly regresses the normalized reward $R$ without target networks~\cite{osband2016deep}. Each critic embeds reflector slots via circular Fourier harmonics $[\cos(m\pi a_{k,0}), \sin(m\pi a_{k,0})]_{m=1}^3$ and radial features, applies 4-head self-attention~\cite{lee2019set}, and concatenates mean/max slot pooling, enforcing exact $K!$ permutation invariance.

Over minibatches $\mathcal{B}$ mixing offline buffer $\mathcal{D}_{\mathrm{off}}$ (ratio $\rho_{\mathrm{off}}$) and online buffer $\mathcal{D}_{\mathrm{on}}$ ($1 - \rho_{\mathrm{off}}$), the critic ensemble minimizes the randomly weighted regression error for epistemic diversity, whereas a squashed-Gaussian actor $\pi_\vartheta(\mathbf{a}\mid\mathbf{s})$~\cite{haarnoja2018soft} optimizes a pessimistic lower-confidence-bound (LCB, $\lambda_{\mathrm{LCB}} = 0.35$) objective with automatic entropy tuning:
\begin{align}
J_Q(\omega_{1:E}) &= \frac{1}{2|\mathcal{B}|}\sum_{j=1}^{E}\sum_{i \in \mathcal{B}} w_{i,j}\big(Q_{\omega_j}(\mathbf{s}_i, \mathbf{a}_i) - R_i\big)^2, \label{eq:critic_loss} \\
J_\pi(\vartheta) &= \mathbb{E}_{\mathbf{s}\sim\mathcal{B},\,\mathbf{a}\sim\pi_\vartheta}\Big[\alpha \log \pi_\vartheta(\mathbf{a}\mid\mathbf{s}) \nonumber \\
&\qquad\qquad\qquad - \big(\mu_Q(\mathbf{s},\mathbf{a}) - \lambda_{\mathrm{LCB}}\,\sigma_Q(\mathbf{s},\mathbf{a})\big)\Big], \label{eq:actor_loss} \\
J(\alpha) &= \mathbb{E}_{\mathbf{s}\sim\mathcal{B},\,\mathbf{a}\sim\pi_\vartheta}\big[-\log\alpha\cdot\big(\log \pi_\vartheta(\mathbf{a}\mid\mathbf{s}) + \bar{\mathcal{H}}\big)\big], \label{eq:ent_loss}
\end{align}
where $\mu_Q$ and $\sigma_Q$ denote ensemble mean and standard deviation (SD). Rather than acting as a greedy point policy, $\pi_\vartheta$ serves as an amortized multimodal proposal generator across separated high-reward polar basins. After a 10-step initial exploration phase ($T = 60$ two-view steps $= 120$ calls total; Algorithm~\ref{alg:rlpd}), each step $t \ge 10$ scores a $512$-candidate pool ($35\%$ actor proposals, $50\%$ multi-scale local perturbations around the top-4 online layouts, and $15\%$ uniform global draws) under the optimistic acquisition utility $U_t(\mathbf{s},\mathbf{a}) = \mu_Q(\mathbf{s},\mathbf{a}) + \beta_t\sigma_Q(\mathbf{s},\mathbf{a})$~\cite{ciosek2019better} ($\beta_t: 1.5 \to 0.15$). The top-16 candidates are refined via $12$ projected Adam ascent steps (UCB-GD, $\eta = 0.04$, $\epsilon = 10^{-8}$):
\begin{equation}
\mathbf{a}^{(m+1)} = \Pi_{\mathcal{A}_{\mathrm{per}}}\!\left(\mathbf{a}^{(m)} + \eta\,\frac{\hat{\mathbf{m}}_m}{\sqrt{\hat{\mathbf{v}}_m} + \epsilon}\right),
\label{eq:ucbgd}
\end{equation}
where $(\hat{\mathbf{m}}_m, \hat{\mathbf{v}}_m)$ denote bias-corrected moments of $\nabla_{\mathbf{a}} U_t(\mathbf{s}, \mathbf{a}^{(m)})$, and $\Pi_{\mathcal{A}_{\mathrm{per}}}$ wraps angular actions $a_{k,0}$ periodically onto $[-1, 1)$ while clamping radial actions $a_{k,1}$ to $[-1, 1]$, before querying 3-D SBR-PTD on the highest-$U_t$ layout.

\emph{Implementation Details:} For epistemic calibration under high update-to-data training ($G = 18$ updates per step once $|\mathcal{D}_{\mathrm{on}}| \ge 6$), each critic head applies LayerNorm with light attention dropout ($p = 0.05$)~\cite{hiraoka2022dropout} and batch-normalized exponential sample weights $w_{i,j} = \tilde{w}_{i,j}/\bar{w}_j$ ($\tilde{w}_{i,j} \sim \mathrm{Exp}(1)$). The four scalar entries of $\mathbf{s}$ comprise valid-ROI ratio, bright-pixel ratio, $\tanh(\mathcal{L}_{\mathrm{clean}}/4)$, and clean true-class probability. When cross-vehicle pretraining is enabled ($220+120$ mode), $|\mathcal{D}_{\mathrm{off}}| = 220$ single-aspect transitions are collected on the two auxiliary vehicles at $\psi \in \{20^\circ, 62^\circ\}$ (strictly outside $[35^\circ, 55^\circ]$ to prevent aspect leakage). Four actor proposals seed the 10-step warm-up alongside structured polar draws, and $\rho_{\mathrm{off}} = \max(0,\, 0.25(1 - t/22))$ anneals linearly to zero by $t = 22$ ($\rho_{\mathrm{off}} \equiv 0$ in zero-prior $0+120$ mode).

\begin{algorithm}[!t]
\caption{Closed-Loop Polar Set-SAC with Incremental 3-D SBR-PTD}
\label{alg:rlpd}
\begin{algorithmic}[1]
\REQUIRE Optional pretrained $(\pi_\vartheta, \{Q_{\omega_j}\}_{j=1}^5)$ and offline buffer $\mathcal{D}_{\mathrm{off}}$ ($\emptyset$ in $0{+}120$ mode), anchor views $\mathcal{V}_{\mathrm{opt}}$, budget $T = 60$ two-view steps.
\STATE Initialize two-level OptiX IAS, lock receive window ($+16\text{ m}$), cache clean $\{I_{\mathrm{base},v}\}$, extract $\mathbf{s}$ and $\mathcal{L}_{\mathrm{clean}}$.
\STATE Set $\mathcal{D}_{\mathrm{on}} \leftarrow \emptyset$, $\mathcal{L}^* \leftarrow \infty$.
\FOR{$t = 0, \dots, T-1$}
    \IF{$t < 10$}
        \STATE Draw warm-up polar action $\mathbf{a}_t$ (actor proposals if pretrained, plus structured near-hull/radial draws).
    \ELSE
        \STATE Sample $512$ candidates ($35\%$ actor proposals, $50\%$ multi-scale local around top-4 layouts, $15\%$ uniform global).
        \STATE Rank by $U_t(\mathbf{s},\mathbf{a}) = \mu_Q + \beta_t \sigma_Q$; refine top-16 via $12$ UCB-GD steps~\eqref{eq:ucbgd}; pick highest-$U_t$ action $\mathbf{a}_t$.
    \ENDIF
    \STATE Project feasible layout $\mathcal{C}_t = \mathcal{T}(\mathbf{a}_t)$ and encode $\mathbf{a}_{\mathrm{eff}} = \mathcal{T}^{-1}(\mathcal{C}_t)$.
    \STATE Render $\{I_v(\mathcal{C}_t)\}_{v\in\mathcal{V}_{\mathrm{opt}}}$ via four-term incremental SBR-PTD~\eqref{eq:four_term}.
    \STATE Compute DI minimax loss $\mathcal{L}_t$~\eqref{eq:loss} and reward $R_t$~\eqref{eq:reward}; append $(\mathbf{s}, \mathbf{a}_{\mathrm{eff}}, R_t)$ to $\mathcal{D}_{\mathrm{on}}$.
    \IF{$\mathcal{L}_t < \mathcal{L}^*$}
        \STATE $\mathcal{L}^* \leftarrow \mathcal{L}_t$, $\mathcal{C}^* \leftarrow \mathcal{C}_t$.
    \ENDIF
    \IF{$|\mathcal{D}_{\mathrm{on}}| \ge 6$}
        \STATE Set $\rho_{\mathrm{off}} = 0$ if $\mathcal{D}_{\mathrm{off}} = \emptyset$ else $\max(0,\, 0.25(1 - t/22))$; run $G = 18$ gradient updates on~\eqref{eq:critic_loss}--\eqref{eq:ent_loss}.
    \ENDIF
\ENDFOR
\RETURN Best feasible 3-D reflector layout $\mathcal{C}^*$.
\end{algorithmic}
\end{algorithm}

\section{Experiments and Results}
\label{sec:experiments}

\subsection{Simulation Alignment, Parameter Settings, and Baseline ATR}
\label{subsec:setup}

Experiments use the three public Air Force Research Laboratory (AFRL) Predict-Lite 3-D armored vehicle geometries at $1{:}1$ scale: the tracked infantry fighting vehicle BMP-2, the wheeled armored personnel carrier BTR-70, and the main battle tank T-72. These three vehicles form the complete intersection of public measured AFRL SAMPLE data and high-detail multi-part Predict-Lite computer-aided design (CAD) models~\cite{lewis2019sample}. Table~\ref{tab:sim_params} lists all radar, reflector, optimizer, and dual-GPU workstation parameters. After aligning CAD and radar azimuth conventions, simulated clean chips attain $+0.406$ ROI normalized cross-correlation with measured SAMPLE chips (versus $-0.001$ unaligned) and background equivalent number of looks (ENL) of $0.58$--$0.67$ (measured: $0.68$--$0.72$).

\begin{table}[!t]
\centering
\scriptsize
\caption{Radar Simulation, Reflector Geometry, and Optimization Parameters}
\label{tab:sim_params}
\setlength{\tabcolsep}{1.2pt}
\begin{tabular*}{\columnwidth}{@{\extracolsep{\fill}}ll@{}}
\toprule
\textbf{Category / Parameter} & \textbf{Setting / Value} \\
\midrule
\multicolumn{2}{@{}l@{}}{\textit{Radar Imaging \& 3-D EM Simulation}} \\
Frequency / $\lambda$ / pol. & $9.6\text{ GHz}$ (X-band) / $3.12\text{ cm}$ / HH \\
Bandwidth / pulse / $f_{\mathrm{s}}$ & $B_{\mathrm{w}}{=}591\text{ MHz}$ / $\tau_{\mathrm{p}}{=}1.0\,\mu\text{s}$ / $738.75\text{ MHz}$ \\
Pulse rep.\ freq.\ / $\Delta\phi$ / $N$ & $300\text{ Hz}$ / $3.48^\circ$ / $1528$ ($17^\circ$), $1621$ ($16^\circ$) \\
Slant range $R_0$ / $\theta_{\mathrm{dep}}$ & $4.65\text{ km}$ ($17^\circ$ SOC) / $4.93\text{ km}$ ($16^\circ$ EOC) \\
Imaging / window / grid & Backproj., Taylor ($\bar{n}{=}4$, $-35\text{ dB}$), $128^2$ ($0.202\text{ m}$) \\
Resolution (az.\ $\times$ slant) & $0.257{\times}0.254\text{ m}$ ($0.297{\times}0.293\text{ m}$ at $-3\text{ dB}$) \\
NESZ / rough soil & $-39\text{ dB}$; $60\text{ m}{\times}60\text{ m}$ Oh ($h_{\mathrm{rms}}{=}7\text{ mm}$, $m_{\mathrm{v}}{=}0.06$) \\
Max bounce / Rx pad & $B = 3$ (GO/Gordon-PO/PTD) / $+16.0\text{ m}$ \\
Local zone $\Omega_{\mathrm{loc}}$ & $3.0\text{ m}$ sphere $\cup$ ($0.85\text{ m}$ rad., $[-0.5,6.0]\text{ m}$) \\
\midrule
\multicolumn{2}{@{}l@{}}{\textit{Physical Trihedral Reflectors \& Constraints}} \\
Count / leg / wall & $K = 4$ / $L_{\mathrm{leg}} = 0.40\text{ m}$ / $d_{\mathrm{w}} = 4.0\text{ mm}$ PEC \\
Clearance / sep.\ / $r_{\max}$ & $d_{\mathrm{clr}}{=}0.45\text{ m}$ / $d_{\mathrm{sep}}{=}0.55\text{ m}$ / $5.40\text{ m}$ \\
Aiming ($\phi^{\mathrm{aim}}, \theta^{\mathrm{aim}}$) & $135^\circ$ polar ($\psi_{\mathrm{ref}} = 45^\circ$), $20^\circ$ el.\ (all methods) \\
Jitter tolerance & $\pm 15\text{ mm}$ XY position, $\pm 3^\circ$ aiming (4 draws) \\
\midrule
\multicolumn{2}{@{}l@{}}{\textit{Polar Set-SAC Optimization \& Workstation}} \\
Offline / online budget & $|\mathcal{D}_{\mathrm{off}}| = 220$ / $120$ calls ($60 \times 2$ views) \\
Critics / UTD / batch & $E = 5$ Set-Attention / $G = 18$ / $|\mathcal{B}| = 48$ \\
$\rho_{\mathrm{off}}$ / $\lambda_{\mathrm{LCB}}$ / $\beta_t$ & $0.193 \to 0$ ($t = 5\dots 22$) / $0.35$ / $1.5 \to 0.15$ \\
UCB-GD refinement & 512 draws $\to$ top-16 $\to$ 12 Adam steps ($\eta{=}0.04$) \\
CPU / RAM / GPUs & Intel Core i9-14900K, $64\text{ GB}$, $2\times$ RTX 4090 D \\
CUDA / OptiX & CUDA 12.8 / OptiX 9.0 \\
\bottomrule
\end{tabular*}
\end{table}

Four ATR architectures are trained on 330 simulated clean SLCs at $17^\circ$ depression across two clutter seeds and three vehicles, covering 55 integer headings in $[10^\circ, 79^\circ]$ ($1^\circ$ step, matching SAMPLE) after carving out three contiguous $5^\circ$ held-out sectors ($[25^\circ, 29^\circ]$, $[45^\circ, 49^\circ]$, and $[65^\circ, 69^\circ]$). Magnitude networks use outer-clutter median normalization, while the complex-valued convolutional neural network (CV-CNN) uses phase-preserving radial log-compression: AConvNet~\cite{chen2016target}, ResNet-18~\cite{he2016deep}, a compact ViT~\cite{dosovitskiy2021image}, and CV-CNN~\cite{zhang2017complex}. All four simulation-trained classifiers reach $100.0\%$ clean accuracy across unseen clutter, the 15 held-out headings on unseen clutter seeds, and $16^\circ$ EOC, while transferring zero-shot to all 307 measured SAMPLE chips at $72.6\%$--$93.8\%$ (Table~\ref{tab:atr_baseline}). Two auxiliary suites evaluate cross-domain and defense transfer: (i) a \emph{Real-Trained} four-model ensemble trained solely on 153 measured $17^\circ$ SAMPLE chips ($99.4\%$--$100.0\%$ on measured $16^\circ$; $60.7\%$--$78.6\%$ clean accuracy on simulated unseen views), and (ii) a \emph{CR-Aware} defense suite trained with random three-reflector augmentation ($100.0\%$ accuracy on clean and unseen random three-reflector scenes).

\begin{table}[!t]
\centering
\scriptsize
\caption{Simulation-Trained Clean Baseline ATR Accuracy (330 Clean Training SLCs)}
\label{tab:atr_baseline}
\setlength{\tabcolsep}{2.2pt}
\begin{tabular*}{\columnwidth}{@{\extracolsep{\fill}}lcccc@{}}
\toprule
Architecture & Unseen Clut. & Unseen Az. & EOC $16^\circ$ & SAMPLE (307) \\
\midrule
AConvNet & $100.0\%$ & $100.0\%$ & $100.0\%$ & $93.8\%$ \\
ResNet-18 & $100.0\%$ & $100.0\%$ & $100.0\%$ & $72.6\%$ \\
ViT & $100.0\%$ & $100.0\%$ & $100.0\%$ & $78.5\%$ \\
CV-CNN & $100.0\%$ & $100.0\%$ & $100.0\%$ & $80.1\%$ \\
\bottomrule
\end{tabular*}
\end{table}

\subsection{Evaluation Protocol and External Baselines}
\label{subsec:protocol}

Following standard comparative protocols in physical scatterer attacks~\cite{peng2022scattering,lemeire2025saipas,zhou2026rlasgm}, the main benchmark compares the proposed method against five representative external baselines under a three-fold, five-seed leave-one-vehicle-out (LOVO) protocol over offline attack priors (holding out the target vehicle from attack prior data while keeping the three-class ATR classifiers fixed; 15 runs per method, white-box AConvNet + ResNet-18 surrogate access, 120 online 3-D EM calls for iterative 3-D optimizers):
\begin{enumerate}
    \item \emph{Random}: feasible random deployment of four $0.40\text{ m}$ corner reflectors ($0$ optimization calls);
    \item \emph{2D-Add}: trust-region BO over a calibrated 2-D linear PSF additive proxy ($0$ online 3-D EM calls and $120$ proxy calls), designed to isolate the physical breakdown of unobstructed linear superposition rather than full multi-mechanism ASCM~\cite{potter1997attributed} or class-prior heuristics (calibration fidelity in Section~\ref{subsec:asc_collapse});
    \item \emph{DE/best/1}: evolutionary search (DE/best/1/bin)~\cite{storn1997differential,qin2025qsma} under the identical 120-call 3-D EM budget;
    \item \emph{TuRBO}: standard Cartesian trust-region BO~\cite{eriksson2019scalable,lemeire2025saipas} with an automatic relevance determination (ARD) Mat\'ern-$5/2$ GP kernel over $(x_k, y_k)$ under the identical 120-call 3-D EM budget;
    \item \emph{REINFORCE}: replay-free on-policy Gaussian policy gradient (RL-ASGM paradigm~\cite{zhou2026rlasgm}) in the identical 8-D polar space ($6$ layouts per policy update, $120$ online 3-D EM calls, evaluated on nominal SOC and CA-CFAR);
    \item \emph{Proposed ($0+120$)} and \emph{Proposed ($220+120$)}: our closed-loop Polar Set-SAC optimizer is evaluated primarily from scratch under a strictly equal zero-offline budget ($0+120$ calls, capturing full online variance) and with cross-vehicle offline prior regularization ($220+120$, using $220$ auxiliary-vehicle transitions). In Table~\ref{tab:main_lovo}, each fold's representative pretrained policy is initialized from a single fixed offline training seed before a five-seed held-out evaluation; independent 15-checkpoint joint pretraining variance is quantified separately in Section~\ref{subsec:ablation}. Internal hybrid BO variants (\emph{Polar-TuRBO} and \emph{Polar-TuRBO-Warm}) are evaluated in Section~\ref{subsec:ablation} to decouple coordinate geometry from search without confounding external baselines.
\end{enumerate}

Out-of-sample testing spans seven unseen platform headings ($\psi \in \{36.0^\circ, 39.0^\circ, 42.5^\circ, 45.5^\circ, 48.0^\circ, 51.0^\circ, 53.5^\circ\}$, combining off-grid $0.5^\circ$ midpoints and the held-out $[45^\circ, 49^\circ]$ training gap) on independent unseen clutter/noise seeds across three regimes: \emph{Nominal} ($17^\circ$ standard operating condition, SOC), \emph{Deployment Jitter} (four uniform draws per layout at $\pm 15\text{ mm}$ position and $\pm 3^\circ$ aiming tolerances on a second clutter seed), and \emph{EOC} ($16^\circ$ depression across four unseen headings on a third clutter seed). Attack efficacy is measured by \emph{clean-correct conditional ASR}. Pre-screener compatibility in a two-stage CFAR-to-ATR pipeline is measured by \emph{central-region CA-CFAR retention}~\cite{rohling1983radar} using a $17 \times 17$ guard window ($\pm 1.62\text{ m}$), a $41 \times 41$ outer reference window ($\pm 4.04\text{ m}$), and nominal Rayleigh $P_{\mathrm{fa}} = 10^{-4}$, requiring an 8-connected cluster of at least $4$ pixels inside the central $24 \times 24$-pixel ($\pm 2.42\text{ m}$) vehicle box. Under this calibrated threshold, clean central retention is $100.0\%$, outer false-alarm rate is $0.17\%$--$0.22\%$, and full-chip detection, including peripheral reflectors, remains $100.0\%$ across all methods. Five-seed macro paired Student-$t$ tests (two-sided 95\% confidence intervals [CIs], $\mathrm{df}=4$) serve as primary cross-fold inference, supplemented by stratified 15-run sign-flip Wilcoxon tests conditioned on the three vehicle folds, both with Holm--Bonferroni adjustment~\cite{holm1979simple} across the four full-suite external baselines.

\subsection{Limitations of Additive Scattering Proxies}
\label{subsec:asc_collapse}

Because analytical 2D-Add exhibits $0.977$ magnitude PSF correlation but $0.539$ isolated complex correlation, re-rendering analytical proxy layouts in 3-D alone could conflate isolated phase mismatch with 3-D scene interactions. Across 45 unseen views ($3$ vehicles $\times 5$ seeds $\times 3$ azimuths $\{39.0^\circ, 45.5^\circ, 51.0^\circ\}$), we therefore rendered each of the $180$ individual 2D-Add reflectors in free space using the standalone three-bounce SBR-PTD solver and summed those four exact isolated complex SLCs coherently onto the clean full-scene vehicle SLC, forming an \emph{Exact-Isolated Full-EM Additive} proxy that has zero isolated phase or PSF error relative to the same three-bounce solver and omits only 3-D vehicle occlusion, shadowing, and multi-bounce coupling.

\begin{figure*}[!t]
  \centering
  \includegraphics[width=0.77\textwidth]{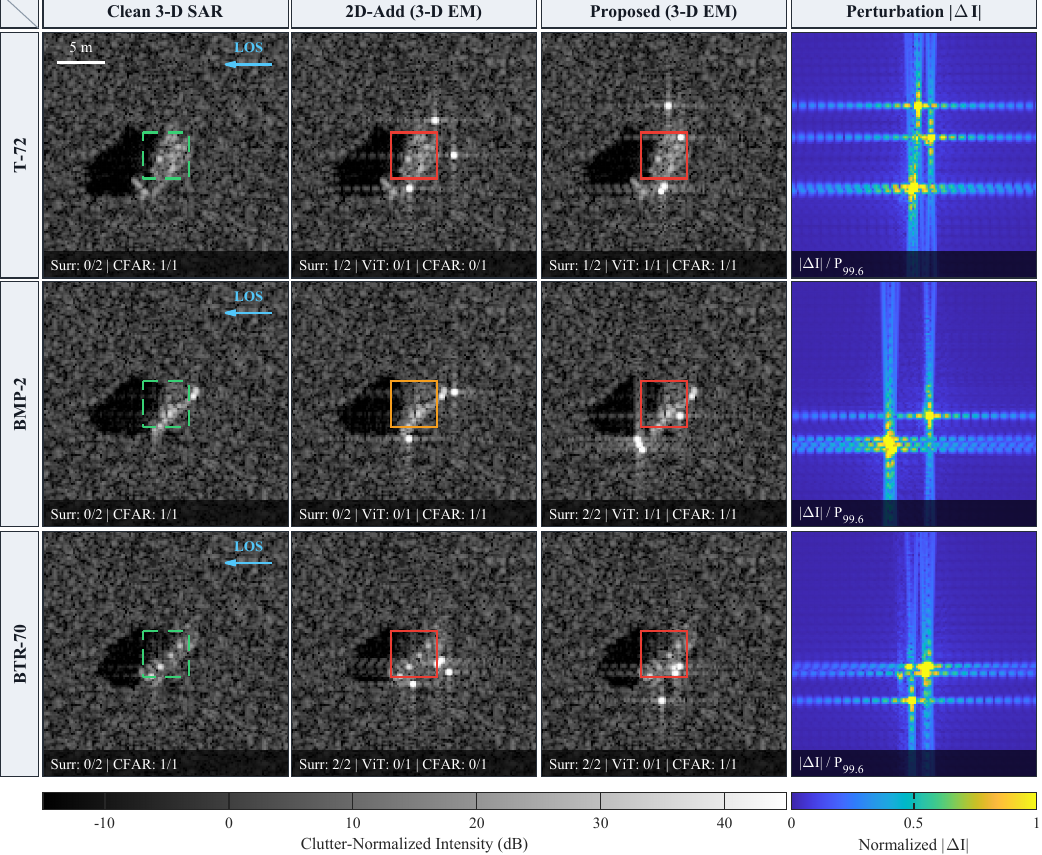}
  \caption{Representative standalone full-scene 3-D SBR-PTD renders in radar slant-range/azimuth coordinates at unseen heading $\psi = 45.5^\circ$ and $17^\circ$ depression across T-72, BMP-2, and BTR-70 (rows from top to bottom; cyan arrow: radar LOS; white scalebar: $5\text{ m}$). Columns from left to right: clean 3-D SAR scene with dashed green $24 \times 24$-pixel central target box; 2D-Add layout in full 3-D EM; Proposed ($220+120$) layout in full 3-D EM (solid orange box denotes $0/2$ surrogate flips; solid red box denotes $\ge 1/2$ surrogate flips); and normalized perturbation magnitude $|\Delta I| / P_{99.6}$ ($\gamma = 0.55$ display scaling). Bottom horizontal colorbars indicate clutter-normalized intensity (dB) for columns 1--3 and normalized $|\Delta I|$ for column 4.}
  \label{fig:qualitative}
\end{figure*}

\begin{table}[!t]
\centering
\scriptsize
\caption{Three-Stage Isolation of Isolated Template Error vs.\ 3-D Scene Interactions on 45 Unseen Views (3 Vehicles $\times$ 5 Seeds $\times$ 3 Azimuths)}
\label{tab:proxy_decomp}
\setlength{\tabcolsep}{2.2pt}
\begin{tabular*}{\columnwidth}{@{\extracolsep{\fill}}lccccc@{}}
\toprule
Vehicle & Anal.\ 2-D & Exact-Iso. & Full 3-D & LOS Occ.\ CRs & Views Occ. \\
\midrule
T-72 & $13.3\%$ & $50.0\%$ & $23.3\%$ & $21/60$ ($35.0\%$) & $86.7\%$ \\
BMP-2 & $100.0\%$ & $63.3\%$ & $10.0\%$ & $34/60$ ($56.7\%$) & $100.0\%$ \\
BTR-70 & $86.7\%$ & $100.0\%$ & $36.7\%$ & $21/60$ ($35.0\%$) & $80.0\%$ \\
\midrule
\textbf{3-Veh.\ Mean} & $\mathbf{66.7\%}$ & $\mathbf{71.1\%}$ & $\mathbf{23.3\%}$ & $\mathbf{76/180}$ ($\mathbf{42.2\%}$) & $\mathbf{88.9\%}$ \\
\bottomrule
\end{tabular*}
\end{table}

As shown in Table~\ref{tab:proxy_decomp}, removing the isolated template and phase mismatch raises apparent additive ASR from $66.7\%$ to $71.1\%$ ($42.2\%$ on ViT). Under full-scene 3-D rendering on identical layouts and aspects, however, conditional ASR drops to $23.3\%$ ($4.4\%$ on ViT). Omitting 3-D scene interactions therefore overestimates conditional ASR by $47.8\text{ pp}$ in the same direction across all three vehicles. Although Table~\ref{tab:proxy_decomp} does not decompose this $47.8\text{ pp}$ gap individually among occlusion, shadow truncation, and multi-bounce coupling, ray-triangle LOS checks from each reflector inner apex toward the radar provide direct geometric evidence that hull blockage is a primary driver: $76/180$ apices ($42.2\%$) are occluded by the vehicle body across $88.9\%$ of views ($100.0\%$ on BMP-2, producing a $126.6\%$ perturbation relative $L_2$ discrepancy). Across all seven unseen azimuths (Table~\ref{tab:main_lovo}), 2D-Add falls from $68.6\%$ apparent proxy ASR to $29.5\%$ in 3-D, while random four-reflector placement reaches only $10.0\%$. Raw reflector RCS without 3-D scene-aware placement does not reliably defeat outer-clutter-normalized ATR.

\subsection{Standalone Full-Scene 3-D Verification of Incremental Solver}
\label{subsec:full_em}

Table~\ref{tab:full_em_verify}(a) benchmarks single-GPU four-reflector incremental synthesis against a persistent GPU full-scene retracing baseline (resident GPU acceleration structures updated per layout without host reload; 30 paired runs across three vehicles) and 135 cold-start standalone renders. Incremental deposition achieves $11.5\times$ algorithmic speedup over persistent full-scene retracing ($2.37\text{ s} \to 0.21\text{ s}$; $6.6\times$ on BMP-2, $8.7\times$ on T-72, $18.6\times$ on BTR-70) and $21.2\times$ per-evaluation speedup ($16.6\times$ amortized over 60 steps including $3.4\text{ s}$ session initialization) over cold-start runs ($4.38\text{ s} \to 0.21\text{ s}$). To verify that localized four-term deposition preserves full-scene three-bounce classification behavior, we rendered all 5 seeds $\times 3$ unseen azimuths ($\{39.0^\circ, 45.5^\circ, 51.0^\circ\}$) for Clean, 2D-Add, Polar-TuRBO, and Proposed ($220+120$) using the standalone full-scene SBR-PTD solver (144 standalone renders total) and paired each render with the incremental solver [Table~\ref{tab:full_em_verify}(b)].

\begin{table}[!t]
\centering
\scriptsize
\caption{Incremental 3-D SBR-PTD Solver Runtime Speedup and Standalone Full-Scene Verification}
\label{tab:full_em_verify}
\setlength{\tabcolsep}{0.6pt}
\begin{tabular*}{\columnwidth}{@{\extracolsep{\fill}}lccccc@{}}
\toprule
\multicolumn{6}{c}{\textit{(a) Single-GPU Incremental Runtime vs.\ Full-Scene 3-D SBR-PTD}} \\
\midrule
Config.\ (Ref.) & Eval (ms) & Speedup & \multicolumn{2}{c}{SLC $L_2$} & $\Delta I$ $L_2$ \\
\midrule
1 CR, T-72 ($3.32\text{ s}$) & $76$--$98$ & $33.9$--$43.7\times$ & \multicolumn{2}{c}{$0.73$--$2.67\%$} & $0.96$--$3.55\%$ \\
2--3 CRs ($3.36\text{ s}$) & $101$--$126$ & $26.7$--$33.1\times$ & \multicolumn{2}{c}{$2.46\%$} & $2.73$--$2.87\%$ \\
4 CRs, Pers.$^{\mathrm{a}}$ ($2.37\text{ s}$) & $206{\pm}24$ & $\mathbf{11.5\times}$ & \multicolumn{2}{c}{$0.63$--$3.32\%$} & --- \\
4 CRs, Cold$^{\mathrm{b}}$ ($4.38\text{ s}$) & $206{\pm}24$ & $21.2\times$ ($16.6\times$) & \multicolumn{2}{c}{$2.23$--$2.81\%$} & $1.40$--$2.16\%$ \\
\midrule
\multicolumn{6}{c}{\textit{(b) Standalone Full-Scene Verification (45 Unseen Views/Method)}} \\
\midrule
Method & Full/Inc. & Agree.\ ($\kappa$) & Full $L_2$ & Ctr.\ $64^2$ & $\Delta I$ $L_2$ \\
\midrule
2D-Add & $23.3$/$24.4$ & $98.9\%$ ($0.969$) & $2.81\%$ & $1.80\%$ & $2.16\%$ \\
Polar-TuRBO & $77.8$/$75.6$ & $95.6\%$ ($0.876$) & $2.23\%$ & $1.50\%$ & $1.40\%$ \\
\textbf{Prop.\ (220+120)} & $\mathbf{85.6}$/$\mathbf{83.3}$ & $\mathbf{97.8\%}$ ($\mathbf{0.915}$) & $2.43\%$ & $1.80\%$ & $1.55\%$ \\
\bottomrule
\end{tabular*}
\parbox{\columnwidth}{\vspace{2pt}\scriptsize $^{\mathrm{a}}$Resident GAS (30 runs): T-72 $8.7\times$ ($1.99 \to 0.23\text{ s}$), BMP-2 $6.6\times$ ($1.19 \to 0.18\text{ s}$), BTR-70 $18.6\times$ ($3.93 \to 0.21\text{ s}$). $^{\mathrm{b}}$Vs.\ 135 cold-start runs (60-eval amortized in parens).}
\end{table}

Across the 45 Proposed ($220+120$) views (90 surrogate classifications), incremental rendering matches the standalone three-bounce solver on $88/90$ decisions ($97.8\%$ flip agreement, Cohen's $\kappa = 0.915$), achieving $100.0\%$ agreement ($\kappa = 1.000$) on ResNet-18, ViT, and CV-CNN and identical $91.1\%$ CA-CFAR retention. Complex relative $L_2$ error averages $2.43\%$ on Proposed ($220+120$) ($2.49\%$ across all 135 attack renders; the $7.52\%$ single-view maximum occurs on an outer $r \approx 5\text{ m}$ 2D-Add layout weakly coupled to hull facets beyond $r_{\mathrm{loc}} = 3.0\text{ m}$), $1.80\%$ within the central $64 \times 64$ target window, and $1.55\%$ on $\Delta I = I_{\mathrm{adv}} - I_{\mathrm{clean}}$. Standalone re-rendering slightly increases Proposed ($220+120$) ASR from $83.3\%$ to $85.6\%$. To empirically verify the $B = 3$ bounce truncation against higher-order paths, we also ran a standalone full-scene SBR-PTD at $B = 4$ across all three vehicles and three unseen azimuths ($\{39.0^\circ, 45.5^\circ, 51.0^\circ\}$, nine paired renders on Proposed $0+120$ layouts): relative to $B = 4$, truncating at $B = 3$ yields $3.33\%$ mean full-SLC complex $L_2$ difference (max $5.98\%$), $2.78\%$ central $64 \times 64$ difference, $2.41\%$ perturbation $\Delta I$ difference, and $100.0\%$ ($18/18$) surrogate decision agreement. Fig.~\ref{fig:qualitative} presents standalone full-scene 3-D SAR chips and coherent perturbation magnitudes $|\Delta I|$ at $45.5^\circ$, showing occluded 2D-Add reflectors failing on BMP-2 ($0/2$ surrogate flips), whereas Proposed ($220+120$) induces bright near-hull flashes coupled with localized shadow modulation that evade surrogates and black-box ViT while preserving central target detectability.

\subsection{Closed-Loop 3-D Attack Performance Against External Baselines}
\label{subsec:main_results}

\begin{table*}[!t]
\centering
\scriptsize
\caption{Three-Fold, Five-Seed LOVO Conditional ASR (\%) and Central CA-CFAR Retention Against External Baselines (5-Seed Macro Mean $\pm$ SD)}
\label{tab:main_lovo}
\setlength{\tabcolsep}{1.8pt}
\begin{tabular*}{\textwidth}{@{\extracolsep{\fill}}lccccccccccccc@{}}
\toprule
\multirow{2}{*}{Method (Off.\,+\,On.\ 3-D Calls)} & \multicolumn{6}{c}{Nominal Unseen Headings ($17^\circ$ SOC)} & \multirow{2}{*}{CFAR} & \multicolumn{2}{c}{Jitter ($\pm 15\text{ mm}/\pm 3^\circ$)} & \multicolumn{2}{c}{EOC ($16^\circ$)} & \multicolumn{2}{c}{CR-Aware Transfer} \\
\cmidrule(lr){2-7}\cmidrule(lr){9-10}\cmidrule(lr){11-12}\cmidrule(lr){13-14}
 & Surr.\ Mean (95\% CI) & AConv & Res18 & ViT & CV-CNN & Real-Tr. & & Surr. & CV-CNN & Surr. & ViT & 2-Mod. & 4-Mod. \\
\midrule
Random (0+0) & $10.0 \pm 11.0$ ($\pm 13.6$) & $13.3$ & $6.7$ & $6.7$ & $22.9$ & $37.8$ & $79.0$ & $9.5 \pm 8.6$ & $23.8$ & $12.5 \pm 13.8$ & $15.0$ & $3.8$ & $3.8$ \\
2D-Add in 3-D (0+0)$^{\mathrm{a}}$ & $29.5 \pm 18.6$ ($\pm 23.1$) & $38.1$ & $21.0$ & $7.6$ & $33.3$ & $42.8$ & $61.0$ & $28.1 \pm 15.7$ & $43.8$ & $30.8 \pm 17.3$ & $13.3$ & $3.8$ & $3.1$ \\
DE/best/1 (0+120) & $64.8 \pm 11.3$ ($\pm 14.1$) & $68.6$ & $61.0$ & $24.8$ & $\mathbf{66.7}$ & $51.9$ & $82.9$ & $65.6 \pm 10.0$ & $\mathbf{66.7}$ & $65.8 \pm 10.4$ & $31.7$ & $20.5$ & $21.9$ \\
TuRBO (0+120) & $66.7 \pm 10.2$ ($\pm 12.7$) & $72.4$ & $61.0$ & $41.9$ & $\mathbf{66.7}$ & $47.3$ & $80.0$ & $65.1 \pm 12.8$ & $\mathbf{66.7}$ & $69.2 \pm 16.6$ & $50.0$ & $25.2$ & $19.3$ \\
REINFORCE (0+120)$^{\mathrm{c}}$ & $68.1 \pm 4.0$ ($\pm 5.0$) & $75.2$ & $61.0$ & $30.5$ & $\mathbf{66.7}$ & --- & $65.7$ & --- & --- & --- & --- & --- & --- \\
\midrule
\textbf{Proposed (0+120)} & $\mathbf{81.9 \pm 6.9}^{\star}$ ($\pm 8.5$) & $89.5$ & $\mathbf{74.3}$ & $47.6$ & $\mathbf{66.7}$ & $54.3$ & $79.0$ & $\mathbf{81.9 \pm 2.6}^{\dagger}$ & $\mathbf{66.7}$ & $\mathbf{81.7 \pm 8.6}$ & $48.3$ & $31.0$ & $23.3$ \\
Proposed (220+120)$^{\mathrm{b}}$ & $80.0 \pm 2.7$ ($\pm 3.4$) & $\mathbf{90.5}$ & $69.5$ & $\mathbf{52.4}$ & $65.7$ & $\mathbf{56.6}$ & $\mathbf{91.4}$ & $80.6 \pm 4.8^{\dagger}$ & $\mathbf{66.7}$ & $80.0 \pm 4.6^{\dagger}$ & $\mathbf{56.7}$ & $\mathbf{36.2}$ & $\mathbf{29.3}$ \\
\bottomrule
\end{tabular*}
\parbox{\textwidth}{\vspace{2pt}\scriptsize Parentheses in Nominal Surr.\ Mean report two-sided Student-$t$ 95\% CI half-widths ($\mathrm{df}=4$). $^{\mathrm{a}}$$0$ online 3-D EM calls and $120$ 2-D proxy calls ($68.6\%$ apparent proxy ASR). $^{\mathrm{b}}$Prior-regularized variant conditioned on a fixed default pretraining seed per fold to isolate online search variance; joint 15-checkpoint evaluation yields $71.9\% \pm 7.4\%$ [$83.8\%$ CFAR; Table~\ref{tab:ablation}(b)]. $^{\mathrm{c}}$Replay-free on-policy Gaussian REINFORCE (RL-ASGM paradigm~\cite{zhou2026rlasgm}) in 8-D polar space ($6$ layouts/update, $120$ calls; evaluated on nominal SOC and CA-CFAR). Paired 5-seed $t$-test (Holm-adjusted across the four full-suite baselines, $p_t < 0.05$): $^{\star}$vs.\ TuRBO, 2D-Add, and Random; $^{\dagger}$vs.\ DE/best/1, 2D-Add, and Random. Full-chip CFAR detection is $100.0\%$ across all methods.}
\end{table*}

\begin{figure*}[!t]
  \centering
  \includegraphics[width=0.84\textwidth]{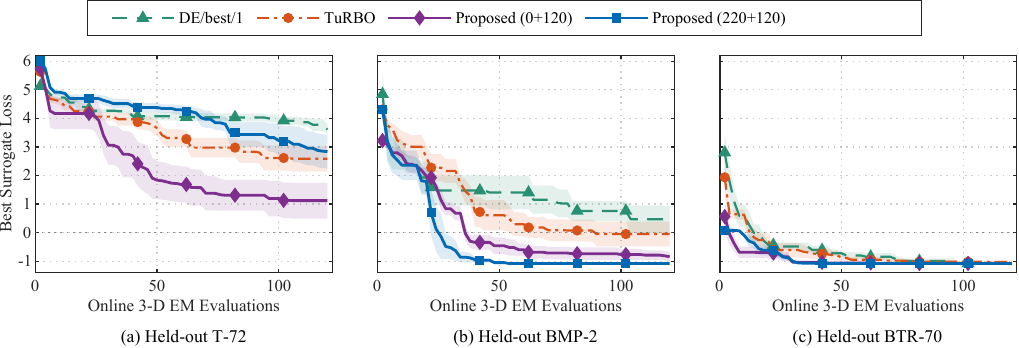}
  \caption{Five-seed convergence trajectories (mean $\pm$ 1 standard error [SE] across five seeds) of best surrogate minimax loss versus online 3-D EM evaluations across (a) held-out T-72, (b) held-out BMP-2, and (c) held-out BTR-70 on a unified vertical scale, comparing external optimizers against zero-prior Proposed ($0+120$) and pretrained Proposed ($220+120$). The horizontal dotted line at $0$ marks the weighted aggregate margin threshold in~\eqref{eq:loss} on boundary optimization aspects ($35^\circ$, $55^\circ$).}
  \label{fig:convergence}
\end{figure*}

\subsubsection{Equal-Budget Efficacy and Cross-Vehicle Prior Regularization}
\begin{figure*}[!t]
  \centering
  \includegraphics[width=0.84\textwidth]{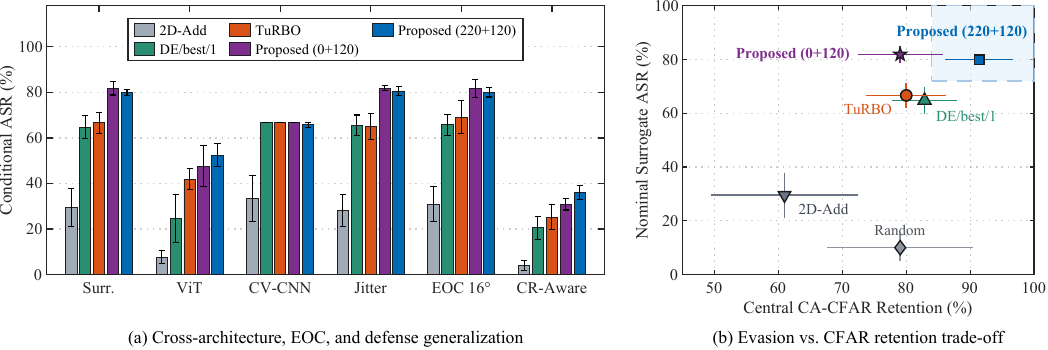}
  \caption{Three-fold, five-seed LOVO generalization and pre-screener compatibility comparison (error bars and crosses denote five-seed macro mean $\pm$ 1 SE): (a) conditional ASR across white-box surrogate (Surr.), black-box architectures (ViT, CV-CNN), $\pm 15\text{ mm}/\pm 3^\circ$ pose jitter, $16^\circ$ depression EOC, and two-model CR-Aware defense transfer for external baselines, Proposed ($0+120$), and Proposed ($220+120$); (b) two-dimensional nominal surrogate ASR versus central CA-CFAR target retention across all six methods, contrasting Proposed ($0+120$) with Proposed ($220+120$) inside the shaded upper-right CFAR-compatible region.}
  \label{fig:lovo_bars}
\end{figure*}

Under a strictly equal zero-offline budget (Table~\ref{tab:main_lovo}, Figs.~\ref{fig:convergence}--\ref{fig:lovo_bars}), \emph{Proposed ($0+120$)} serves as our primary from-scratch Polar Set-SAC optimizer and attains the highest nominal surrogate ASR ($81.9\% \pm 6.9\%$), jitter ASR ($81.9\% \pm 2.6\%$), and $16^\circ$ EOC ASR ($81.7\% \pm 8.6\%$). Across the five seed macros, it outperforms Cartesian TuRBO by $+15.2 \pm 11.9\text{ pp}$ on nominal ASR (Holm-adjusted $p_t = 0.0478$, $11/1/3$ wins/ties/losses across 15 runs), beats replay-free on-policy REINFORCE ($68.1\% \pm 4.0\%$, $30.5\%$ ViT, $65.7\%$ CFAR) by $+13.8\text{ pp}$ in the identical polar space, and beats DE/best/1 on jitter ASR ($+16.3 \pm 12.1\text{ pp}$, $p_t = 0.0401$) and 40-call surrogate loss ($\mathcal{L}_{40} = 0.44$ versus $1.65$, $p_t = 0.0260$), while matching all iterative baselines on CV-CNN ($66.7\%$).

Incorporating two-vehicle offline transitions in \emph{Proposed ($220+120$)} acts as cross-vehicle prior regularization, trading white-box surrogate fitting under heterogeneous target shift for lower cross-seed variance and stronger pre-screener compatibility. When initialized from a well-aligned representative checkpoint per fold (Table~\ref{tab:main_lovo}), online adaptation maintains $80.0\% \pm 2.7\%$ nominal, $80.6\%$ jitter, and $80.0\%$ EOC ASR while improving black-box ViT ($47.6\% \to 52.4\%$), EOC ViT ($48.3\% \to 56.7\%$), CR-Aware transfer ($31.0\% \to 36.2\%$), and central CA-CFAR retention ($79.0\% \to 91.4\%$). Across all 15 independent pretraining checkpoints [Table~\ref{tab:ablation}(b)], this regularization trade-off remains consistent: nominal surrogate ASR decreases ($71.9\% \pm 7.4\%$ versus $83.3\% \pm 9.7\%$) due to heavy-hull T-72 prior shift, while CA-CFAR retention rises ($83.8\%$ versus $75.2\%$) and jitter dispersion drops by half ($5.5\%$ versus $10.8\%$). Under $\pm 15\text{ mm}$ ($\approx \pm\lambda/2$) position jitter, phase-sensitive CV-CNN remains steady at $66.7\% \pm 0.0\%$ across all iterative 3-D methods, showing resilience to carrier-phase randomization.

\subsubsection{Multi-Clutter Generalization and Per-Vehicle Resilience}
\begin{figure*}[!t]
  \centering
  \includegraphics[width=0.84\textwidth]{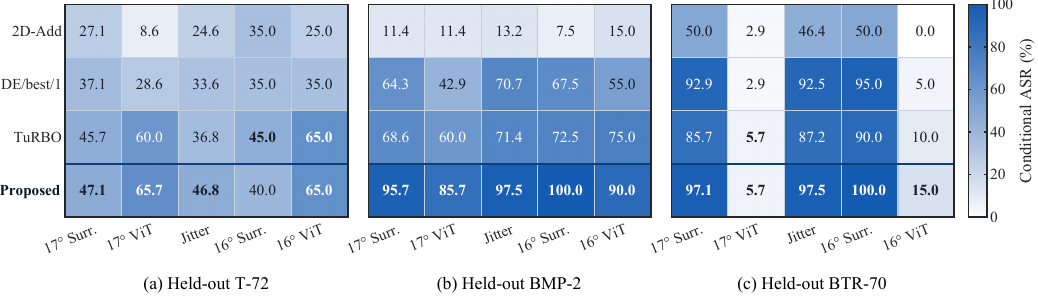}
  \caption{Per-vehicle five-seed conditional ASR (\%) matrices across five evaluation regimes ($17^\circ$ nominal surrogate, $17^\circ$ black-box ViT, $\pm 15\text{ mm}/\pm 3^\circ$ jitter surrogate, $16^\circ$ EOC surrogate, and $16^\circ$ EOC ViT) on (a) held-out T-72, (b) held-out BMP-2, and (c) held-out BTR-70, where Proposed denotes pretrained Proposed ($220+120$). Cell entries denote five-seed mean conditional ASR to one decimal place, with boldface marking column-wise maxima.}
  \label{fig:per_vehicle}
\end{figure*}

Re-evaluating all optimized layouts across four additional unseen $K$-distributed clutter and thermal-noise seeds (five clutter realizations total, seven unseen azimuths each) shows that rankings do not depend on background speckle realization: Proposed ($220+120$) maintains $79.0\% \pm 1.7\%$ grand-mean surrogate ASR (range $[76.7\%, 81.0\%]$), ahead of DE/best/1 ($66.4\% \pm 2.3\%$), TuRBO ($66.2\% \pm 1.5\%$), 2D-Add ($28.7\% \pm 1.7\%$), and Random ($10.5\% \pm 1.7\%$). Per-vehicle breakdowns (Fig.~\ref{fig:per_vehicle}) reveal clear target and architecture asymmetry: Proposed ($220+120$) reaches $95.7\% \pm 6.4\%$ on BMP-2 and $97.1\% \pm 3.9\%$ on BTR-70 ($100.0\%$ EOC on both), whereas heavy-armored T-72 is markedly harder ($47.1\% \pm 8.1\%$ surrogate, $65.7\%$ ViT). By contrast, zero-prior Proposed ($0+120$) reaches $64.3\% \pm 16.8\%$ nominal, $62.5\%$ EOC, and $74.3\%$ black-box ViT ASR on T-72, confirming that Fig.~\ref{fig:per_vehicle}(a) reflects the worst-case heavy-hull boundary under light-vehicle prior shift. Two physical mechanisms explain the hardest cross-architecture cases. First, CV-CNN sustains $0.0\%$ ASR on T-72 across all methods despite $97.1\%$--$100.0\%$ vulnerability on BMP-2 and BTR-70: the composite turret, side skirts, and track cavities of T-72 form a dense internal cluster of dominant scatterers whose inter-scatterer relative phase coherence persists even when four external reflectors alter the magnitude envelope. Second, ViT resists perturbation on BTR-70 ($0.0\%$--$5.7\%$ nominal across methods) because global self-attention aggregates long-range contour and shadow context across the elongated wheeled hull, diluting the localized high-frequency reflector glints that readily mislead CNNs. Reflector-augmented training (CR-Aware) reduces non-adaptive transfer from $80.0\%$ to $36.2\%$ (two-model) and $29.3\%$ (four-model), providing substantial but partial mitigation.

\subsection{Physical Deployment Characteristics, CA-CFAR Compatibility, and Dual-GPU Runtime}
\label{subsec:spatial}

\begin{figure*}[!t]
  \centering
  \includegraphics[width=0.84\textwidth]{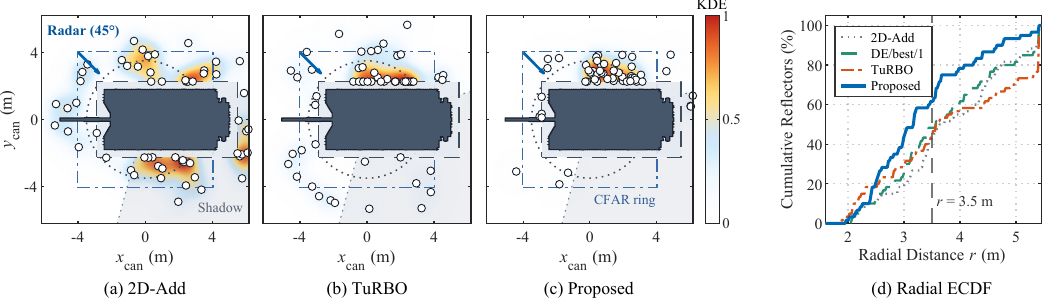}
  \caption{Three-dimensional spatial deployment mechanism and radial compactness across 60 optimized reflectors per method (Proposed denotes pretrained $220+120$). (a)--(c) Normalized kernel density estimation (KDE) maps and reflector centers (white circles) for 2D-Add, TuRBO, and Proposed in hull-normalized canonical coordinates $(x_{\mathrm{can}}, y_{\mathrm{can}})$, mapping each vehicle's $(\varphi_k, \delta_k)$ onto the reference $1{:}1$ T-72 exclusion box (dashed inner rectangle) and CAD contour. The navy arrow marks right-looking radar incidence at $\psi_{\mathrm{ref}} = 45^\circ$, the shaded lower-right sector marks the leeward shadow ($|\Delta\varphi_k| > 120^\circ$), the dash-dot square marks the $\pm 4.04\text{ m}$ CA-CFAR reference ring, and the dotted circle marks $r = 3.5\text{ m}$. (d) Empirical radial cumulative distribution $F(r) = \mathbb{P}(\sqrt{x_k^2 + y_k^2} \le r)$ showing near-hull concentration inside $r \le 3.5\text{ m}$.}
  \label{fig:spatial}
\end{figure*}

To explain physically how closed-loop 3-D optimization achieves evasion while avoiding CA-CFAR reference-window self-masking, Table~\ref{tab:spatial_runtime} and Fig.~\ref{fig:spatial} analyze the spatial distribution of all $60$ optimized reflectors ($3$ vehicles $\times 5$ seeds $\times 4$ reflectors) per method alongside dual-GPU optimization wall-clock cost.

\begin{table}[!t]
\centering
\scriptsize
\caption{3-D Spatial Placement Statistics (60 Reflectors/Method), Central CA-CFAR Retention, and Dual-GPU Per-Target Runtime}
\label{tab:spatial_runtime}
\setlength{\tabcolsep}{1.6pt}
\begin{tabular*}{\columnwidth}{@{\extracolsep{\fill}}lcccccc@{}}
\toprule
Method & $\bar{\delta}$ (m) & Illum.\ Flk. & Shadow & $r > 3.5\text{ m}$ & CFAR & 2-GPU \\
\midrule
Random & $0.94{\pm}0.69$ & $40.0\%$ & $40.0\%$ & $46.7\%$ & $79.0\%$ & $0.0\text{ s}$ \\
2D-Add & $0.97{\pm}0.81$ & $48.3\%$ & $38.3\%$ & $56.7\%$ & $61.0\%$ & $3.3\text{ s}$ \\
DE/best/1 & $0.96{\pm}0.84$ & $68.3\%$ & $15.0\%$ & $51.7\%$ & $82.9\%$ & $13.7\text{ s}$ \\
TuRBO & $1.11{\pm}1.14$ & $71.7\%$ & $15.0\%$ & $56.7\%$ & $80.0\%$ & $14.9\text{ s}$ \\
Proposed (0+120) & $\mathbf{0.49{\pm}0.58}$ & $\mathbf{86.7\%}$ & $\mathbf{3.3\%}$ & $\mathbf{26.7\%}$ & $79.0\%$ & $29.1\text{ s}^{\mathrm{a}}$ \\
\textbf{Proposed (220+120)} & $0.71{\pm}0.62$ & $83.3\%$ & $6.7\%$ & $38.3\%$ & $\mathbf{91.4\%}$ & $53.5\text{ s}^{\mathrm{b}}$ \\
\bottomrule
\end{tabular*}
\parbox{\columnwidth}{\vspace{2pt}\scriptsize Illum.\ Flk.: $|\Delta\varphi_k| \le 90^\circ$; Shadow: $|\Delta\varphi_k| > 120^\circ$. $^{\mathrm{a}}$60 two-view parallel steps on $2\times$ RTX 4090 D with batched GPU critics ($51.0\text{ s}$ sequential; vs.\ $\approx 142\text{ s}$ 2-GPU persistent EM). $^{\mathrm{b}}$Measured under unvectorized per-head loop ($14.9\text{ s}$ EM+DI + $38.6\text{ s}$ RL/UCB-GD); identical $\approx 30\text{ s}$ online cost under batched critic execution.}
\end{table}

Three physical mechanisms emerge clearly in Fig.~\ref{fig:spatial}. First, optimizing on a 2-D linear proxy (2D-Add) places $38.3\%$ of reflectors inside the leeward shadow cone ($|\Delta\varphi_k| > 120^\circ$) because injecting bright synthetic PSFs into dark shadow pixels perturbs 2-D convolutional neural network (CNN) features; in 3-D propagation, those reflectors are blocked by the hull, explaining the $42.2\%$ LOS occlusion rate in Table~\ref{tab:proxy_decomp}. Second, closed-loop 3-D feedback moves reflectors onto the illuminated flank ($83.3\%$--$86.7\%$ across both Proposed variants) at $\bar{\delta} = 0.49$--$0.71\text{ m}$ ($\approx 2$--$3$ resolution cells from the hull). Because $\pm 15\text{ mm}$ ($\approx \pm\lambda/2$) position jitter randomizes two-way X-band carrier phase across $[-2\pi, +2\pi]$ without degrading either magnitude surrogates ($80.6\%$--$81.9\%$) or phase-preserving CV-CNN ($66.7\% \pm 0.0\%$), evasion relies on reshaping the spatial configuration of dominant scattering centers across adjacent resolution cells, Taylor sidelobe masking, and local shadow/multi-bounce modulation rather than fragile sub-wavelength destructive phase cancellation. Third, placement geometry governs CA-CFAR pre-screener compatibility rather than radar invisibility, since $+20.4\text{ dBsm}$ reflectors remain detectable under full-chip or order-statistic CFAR (OS-CFAR). When reflectors fall outside the central $\pm 2.42\text{ m}$ ($24 \times 24$-pixel) vehicle box yet inside the $\pm 4.04\text{ m}$ ($41 \times 41$-pixel) CA-CFAR reference ring, as occurs for $81.7\%$ of 2D-Add reflectors, they inflate the local clutter estimate and self-mask central vehicle detections ($61.0\%$ retention). In contrast, Proposed ($220+120$) places $38.3\%$ of reflectors inside or straddling the $\pm 2.42\text{ m}$ target core ($61.7\%$ within $r \le 3.5\text{ m}$), retaining $91.4\%$ central detection without an explicit CFAR penalty.

\emph{Two-Stage Pipeline and Sector Sensitivity:} Evaluating a 75th-percentile OS-CFAR pre-screener (outer false-alarm rate $0.01\%$--$0.09\%$) confirms $100.0\%$ central core detection across all evaluated methods. Moreover, when each $128 \times 128$ chip is re-cropped onto the actual CA-CFAR or OS-CFAR detection-cluster centroid (mean pull $2.41$--$3.45\text{ m}$), end-to-end surrogate ASR remains $80.0\%$ under both CA- and OS-CFAR re-centering for Proposed ($0+120$), and $80.0\%$ / $78.6\%$ for Proposed ($220+120$), outperforming re-centered TuRBO ($69.0\%$ / $66.7\%$) and DE/best/1 ($68.1\%$ / $63.3\%$). Sweeping out-of-sector headings $\psi \in [20^\circ, 70^\circ]$ ($5^\circ$ step) further defines the fixed-boresight operating envelope: Proposed ($0+120$) and ($220+120$) sustain $70.0\%$--$96.7\%$ and $76.7\%$--$86.7\%$ inside $[35^\circ, 55^\circ]$, hold $46.7\%$--$56.7\%$ at $\pm 15^\circ$ ($30^\circ$, $60^\circ$), and roll off smoothly to $23.3\%$--$36.7\%$ at $\pm 25^\circ$ ($20^\circ$, $70^\circ$).

\emph{Dual-GPU Wall-Clock Runtime:} On $2\times$ RTX~4090~D GPUs, evaluating $\{35^\circ, 55^\circ\}$ concurrently takes $14.9\text{ s}$ for 120 incremental EM and DI calls ($12.4\text{ s}$ ray tracing). Sequential per-head critics add $36.1$--$38.6\text{ s}$ ($51.0$--$53.5\text{ s}$ total); batching all $E = 5$ set-attention critics into a single GPU tensor with fused \texttt{AdamW} cuts RL/UCB-GD overhead by $6.3\times$ and lowers end-to-end Proposed ($0+120$) runtime to $29.1 \pm 6.3\text{ s}$ ($78.6\% \pm 9.2\%$ nominal ASR under independent batched-GPU random draws and fused \texttt{AdamW}, within $0.5\text{ SE}$ of Table~\ref{tab:main_lovo}), within $2.1\text{ s}$ of replay-free 120-call REINFORCE ($27.0 \pm 6.8\text{ s}$) and $4.9\times$ faster than dual-GPU persistent full-scene retracing ($\approx 142\text{ s}$). Under a $2\times$ budget ($240$ calls, $51.6$--$63.1\text{ s}$), DE/best/1 still trails at $76.7\% \pm 7.8\%$ ($31.4\%$ ViT), while TuRBO ($82.9\%$, $60.0\%$ CFAR) and Polar-TuRBO ($83.3\%$, $81.9\%$ CFAR) require twice the 3-D EM calls and roughly twice the wall-clock time to reach parity.

\subsection{Ablation Study: Geometry, Optimizer, and Prior Boundaries}
\label{subsec:ablation}

We conduct a two-level three-vehicle LOVO ablation study (Table~\ref{tab:ablation}, Fig.~\ref{fig:ablation}) to decouple (a) coordinate parameterization from search algorithm, and (b) internal search modules (UCB-GD, Local Search) from regularization modules (DI, Offline Prior) under a paired 15-checkpoint protocol (five independent auxiliary checkpoints per fold shared identically across offline variants).

\begin{table}[!t]
\centering
\scriptsize
\caption{Two-Level 3-Vehicle LOVO Ablation Study: (a) Parameterization vs.\ Optimizer Decoupling and (b) Paired 5-Checkpoint/Fold Internal Component Ablation (5-Seed Macro Mean $\pm$ SD)}
\label{tab:ablation}
\setlength{\tabcolsep}{1.5pt}
\begin{tabular*}{\columnwidth}{@{\extracolsep{\fill}}lccccc@{}}
\toprule
\multicolumn{6}{c}{\textit{(a) 3-Vehicle LOVO Geometry \& Optimizer Decoupling}} \\
\midrule
Variant & Nom.\ Surr. & Loss (40) & Nom.\ ViT & CR-Aw. & CFAR \\
\midrule
TuRBO$^{\mathrm{b}}$ & $66.7{\pm}10.2$ & $1.32{\pm}0.51$ & $41.9$ & $25.2$ & $80.0$ \\
Polar-TuRBO$^{\mathrm{b}}$ & $75.7{\pm}13.5$ & $1.68{\pm}0.31$ & $41.0$ & $23.8$ & $74.3$ \\
Polar-TuRBO-W$^{\mathrm{a}}$ & $75.7{\pm}3.1$ & $1.73{\pm}0.27$ & $36.2$ & $15.7$ & $64.8$ \\
Prop.\ (0+120)$^{\mathrm{b}}$ & $\mathbf{81.9{\pm}6.9}$ & $\mathbf{0.44{\pm}0.46}$ & $47.6$ & $31.0$ & $79.0$ \\
\textbf{Prop.\ (220+120)}$^{\mathrm{a}}$ & $80.0{\pm}2.7$ & $0.80{\pm}0.08$ & $\mathbf{52.4}$ & $\mathbf{36.2}$ & $\mathbf{91.4}$ \\
\midrule
\multicolumn{6}{c}{\textit{(b) 3-Vehicle Paired 5-Checkpoint/Fold Internal Component Ablation}} \\
\midrule
Variant & Nom.\ Surr. & Jit.\ Surr. & Nom.\ ViT & Jit.\ ViT & CFAR \\
\midrule
w/o UCB-GD & $75.7{\pm}8.0$ & $71.9{\pm}7.6$ & $40.0{\pm}14.5$ & $38.6$ & $74.3{\pm}11.0$ \\
w/o Local & $75.2{\pm}10.3$ & $73.1{\pm}8.9$ & $44.8{\pm}18.6$ & $41.7$ & $\mathbf{86.7{\pm}12.8}$ \\
w/o DI & $77.6{\pm}11.7$ & $77.1{\pm}11.6$ & $\mathbf{47.6{\pm}15.8}$ & $49.8$ & $74.3{\pm}8.7$ \\
w/o Prior & $\mathbf{83.3{\pm}9.7}$ & $\mathbf{81.3{\pm}10.8}$ & $\mathbf{47.6}{\pm}32.8$ & $\mathbf{53.3}$ & $75.2{\pm}11.9$ \\
\textbf{Prop.\ (220+120)} & $71.9{\pm}\mathbf{7.4}$ & $73.6{\pm}\mathbf{5.5}$ & $45.7{\pm}17.4$ & $50.5$ & $83.8{\pm}13.7$ \\
\bottomrule
\end{tabular*}
\parbox{\columnwidth}{\vspace{2pt}\scriptsize $^{\mathrm{a}}$$220{+}120$ calls (Warm = top-8 offline init). $^{\mathrm{b}}$$0{+}120$ online 3-D EM calls. Panel~(a) shares the main 5-seed LOVO online suite (Table~\ref{tab:main_lovo}); Panel~(b) uses a separate 5-seed ablation suite paired with the 5 independent pretraining checkpoints per fold, accounting for the minor shift between zero-prior rows ($81.9\%$ vs.\ $83.3\%$).}
\end{table}

\subsubsection{Parameterization, Equal-Budget Optimizer, and Prior Decoupling}
\begin{figure*}[!t]
  \centering
  \includegraphics[width=0.84\textwidth]{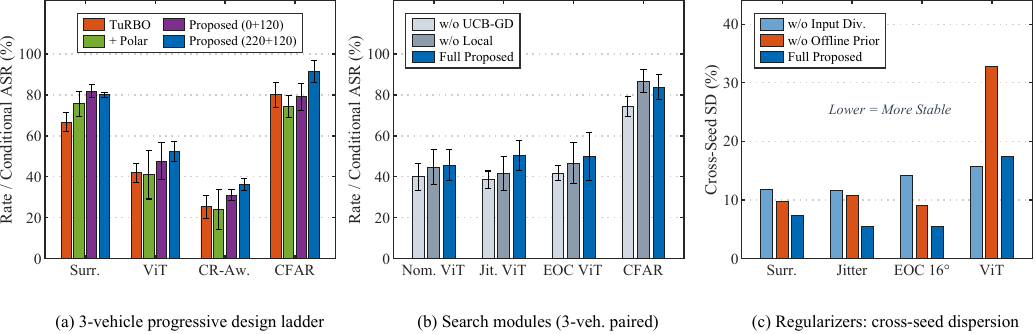}
  \caption{Three-vehicle LOVO ablation study: (a) progressive design ladder from Cartesian TuRBO to Polar-TuRBO (+Polar), zero-prior Proposed ($0+120$), and pretrained Proposed ($220+120$) ($\text{mean} \pm 1\text{ SE}$); (b) paired 15-checkpoint search-module ablation (UCB-GD and Local Search vs.\ Full Proposed, $220+120$) on black-box ViT transfer and central CA-CFAR retention ($\text{mean} \pm 1\text{ SE}$); (c) regularization role of input diversity (DI) and auxiliary offline prior in reducing cross-seed ASR standard deviation (SD, lower is more stable).}
  \label{fig:ablation}
\end{figure*}

As summarized in Table~\ref{tab:ablation}(a) and Fig.~\ref{fig:ablation}(a), grafting our polar parameterization and circular periodic chordal Mat\'ern-$5/2$ kernel onto TuRBO (\emph{Polar-TuRBO}) lifts three-vehicle nominal ASR by $+9.0\text{ pp}$ ($66.7\% \to 75.7\%$), though 40-call loss starts higher while fitting four periodic GP lengthscales. Warm-starting Polar-TuRBO with top-8 offline layouts (\emph{Polar-TuRBO-Warm}) narrows online dispersion without raising terminal ASR and degrades CA-CFAR retention to $64.8\%$. In the same polar space, zero-prior \emph{Proposed ($0+120$)} adds another $+6.2\text{ pp}$ nominal ASR ($81.9\%$) and cuts 40-call loss sharply ($0.44$ versus $1.68$, $p_t = 0.0099$). Adding the 220-transition prior (\emph{Proposed ($220+120$)}) further halves cross-seed SD ($6.9\% \to 2.7\%$) and primarily strengthens black-box ViT transfer, CR-Aware transfer ($+20.5\text{ pp}$ over Polar-TuRBO-Warm, $p_t = 0.0104$), and central CA-CFAR retention ($91.4\%$), while terminal white-box surrogate ASR remains statistically comparable to Polar-TuRBO.

\subsubsection{Paired Three-Vehicle Component Roles: Search vs.\ Regularization}
While Table~\ref{tab:main_lovo} conditions five online seeds per fold on one preset checkpoint, Table~\ref{tab:ablation}(b) and Fig.~\ref{fig:ablation}(b)--(c) train five independent offline pools and checkpoints per LOVO fold ($15$ frozen checkpoints total, shared identically across offline variants) to measure joint pretraining and online variance across all three vehicles. Because BMP-2 and BTR-70 saturate near the $-1.08$ margin floor across variants ($84.3\%$--$100.0\%$ surrogate ASR), internal components split cleanly into two functional roles.

First, \emph{search modules} [Fig.~\ref{fig:ablation}(b)] drive fine-grained basin exploitation on hard targets and black-box transfer. Lighter vehicles (BMP-2 and BTR-70) readily saturate the surrogate margin floor, but defeating the heavily armored T-72 requires precise near-hull placement: ablating UCB-GD gradient refinement or local perturbation causes T-72 black-box ViT transfer to drop from $54.3\%$ to $17.1\%$ and $34.3\%$, respectively, accompanied by an $8.8$--$11.9\text{ pp}$ loss in three-vehicle jitter ViT and a $9.5\text{ pp}$ drop in CA-CFAR retention without UCB-GD [Table~\ref{tab:ablation}(b)].

Second, \emph{regularization modules} [DI and auxiliary prior, Fig.~\ref{fig:ablation}(c)] trade unshifted white-box surrogate fitting for cross-seed stability and CA-CFAR compatibility. Removing DI raises unshifted surrogate ASR on T-72 but degrades BTR-70, reduces three-vehicle CA-CFAR retention by $9.5\text{ pp}$ ($83.8\% \to 74.3\%$), and more than doubles cross-seed SD on jitter and $16^\circ$ EOC. Similarly, omitting offline pretraining raises three-vehicle white-box surrogate ASR ($83.3\%$ versus $71.9\%$, $p_t = 0.0051$) because pretraining solely on lighter armored carriers (BMP-2, BTR-70) induces prior shift on heavy-turreted T-72. Retaining the prior, however, lifts BMP-2 black-box ViT by $20.0\text{ pp}$, raises three-vehicle CA-CFAR retention by $8.6\text{ pp}$ ($75.2\% \to 83.8\%$), and nearly halves cross-seed dispersion across jitter, EOC, and nominal ViT [Table~\ref{tab:ablation}(b)].

\section{Discussion and Limitations}
\label{sec:discussion}

The scene-interaction study (Table~\ref{tab:proxy_decomp}), standalone solver verification (Table~\ref{tab:full_em_verify}), and LOVO benchmarks (Tables~\ref{tab:main_lovo}--\ref{tab:ablation}) show that closed-loop 3-D visibility feedback and near-ground polar search jointly determine physical SAR attack effectiveness under tight evaluation budgets. Several practical limitations and operational boundaries warrant discussion.

First, in line with current passive SAR attack studies, all reflector-perturbed evaluations remain simulation-based and truncate ray tracing at $B = 3$ bounces (empirically verified against $B = 4$ in Section~\ref{subsec:full_em}). Although clean renders align with measured SAMPLE signatures and incremental synthesis tracks standalone three-bounce SBR-PTD closely, anechoic or outdoor range measurements remain necessary to validate higher-order cavity-ground coupling and field fabrication tolerances. Furthermore, our study considers single-channel HH spotlight SAR. Because metallic trihedrals exhibit strong odd-bounce co-polarized symmetry whereas armored hulls generate mixed double-bounce and cross-polarized returns, full-polarimetric (PolSAR) decomposition or interferometric height consistency checks represent natural physical countermeasures against passive trihedral deception.

Second, reducing single-layout 3-D electromagnetic evaluation to the sub-second regime shifts the remaining wall-clock sensitivity toward the optimizer. Although batched GPU critics keep total search time under $30\text{ s}$, Gaussian-process search (Polar-TuRBO) can reach comparable terminal ASR when granted double the query and wall-clock budget. Polar Set-SAC therefore delivers its strongest return in query-limited settings or larger, slower multi-bounce scenes, and capturing its lightweight critic updates via CUDA Graphs can further compress residual Python dispatch overhead.

Third, our experiments cover the three public armored vehicles shared between SAMPLE and $1{:}1$ Predict-Lite CAD models under white-box surrogate access and fixed sector-midpoint aiming ($\psi_{\mathrm{ref}} = 45^\circ$). Against maneuvering airborne platforms with wide or unknown heading sectors beyond roughly $\pm 20^\circ$, monostatic trihedral RCS roll-off necessitates staggered multi-azimuth reflector deployment. Extending 3-D CAD benchmarks to larger target taxonomies (e.g., 10-class MSTAR), adding adaptive $\rho_{\mathrm{off}}$ gating to mitigate light-to-heavy hull prior shift, and exploring defense-aware optimization against CR-Aware ensembles remain important directions for future work.

\section{Conclusion}
\label{sec:conclusion}

This article presented a closed-loop 3-D coherent scattering framework for passive corner-reflector attacks against SAR ATR. Three main conclusions follow. First, linear 2-D superposition severely overstates physical attack feasibility because it overlooks hull occlusion, shadow truncation, and near-field multi-bounce coupling; partitioning scattered rays strictly by first-bounce origin over a two-level OptiX hierarchy makes three-bounce coherent rendering fast enough for closed-loop search without sacrificing downstream decision fidelity. Second, aligning the action space to radar-referenced near-ground polar geometry and exploiting permutation-invariant set-attention critics with UCB-GD enables sample-efficient from-scratch optimization under tight 120-query budgets. Third, closed-loop 3-D visibility feedback naturally concentrates reflectors along illuminated near-hull flanks, preserving central CA-CFAR target detection alongside ATR evasion, while cross-vehicle offline pretraining acts as a variance- and CFAR-stabilizing regularizer whose trade-offs under heavy-hull shift motivate future adaptive prior gating.

\section*{Acknowledgment}

During the preparation of this manuscript, the authors used DeepSeek V4.1 for the purposes of converting handwritten formulas to \LaTeX{}, formatting tables, equations, and figures in \LaTeX{}, and English grammar checking. The authors have reviewed and edited the output and take full responsibility for the content of this publication.

\renewcommand{\IEEEbibitemsep}{0pt plus 0.2pt}

\end{document}